\def\ARXIV{}
\documentclass[11pt]{article}
\pdftrailerid{}
\ifdefined\ARXIV
  \usepackage[preprint]{acl}
\else
  \usepackage[review]{acl}
\fi
\newcommand{\arxivonly}[1]{\ifdefined\ARXIV #1\fi}
\ifdefined\ARXIV\AtBeginDocument{\hypersetup{pdftitle={Do Empathy Rewards Reflect Real Users?},pdfauthor={Xinche Zhang, Runmin Gan, Shanghong Xie, Zhiyuan Ma, Tianlin Huo, Sen Song}}}\fi
\usepackage{times}
\usepackage{latexsym}
\usepackage[scaled=0.9]{helvet}
\usepackage[T1]{fontenc}
\usepackage[utf8]{inputenc}
\usepackage{microtype}
\usepackage{graphicx}
\usepackage{booktabs}
\usepackage{multirow}
\usepackage{array}
\usepackage{placeins}
\usepackage{amsmath}
\usepackage{amssymb}
\usepackage{pgfplots}
\usetikzlibrary{patterns,calc,arrows.meta}
\pgfplotsset{compat=1.17}
\definecolor{cBlue}{HTML}{2A78D6}
\definecolor{cOrange}{HTML}{EB6834}
\definecolor{cAqua}{HTML}{1BAF7A}
\definecolor{cViolet}{HTML}{6250D6}
\newcommand{\pc}{\textsc{PsychoCounsel}}
\newcommand{\rlver}{\textsc{RLVER}}
\newcommand{\cut}{\textcolor{black!50}{[\,\dots]}}

\makeatletter

\newcommand{\N}[1]{\@ifundefined{n@#1}{\errmessage{undefined number #1}\textbf{??}}{\csname n@#1\endcsname}}
\makeatother
\expandafter\def\csname n@S.lang.n\endcsname{206}
\expandafter\def\csname n@S.lang.nvar\endcsname{9}
\expandafter\def\csname n@S.pc.q\endcsname{+3.1}
\expandafter\def\csname n@S.wr4.q\endcsname{+0.8}
\expandafter\def\csname n@T3.ntrain\endcsname{1,055}
\expandafter\def\csname n@acc.prism.pc\endcsname{.677}
\expandafter\def\csname n@acc.prism.wr4\endcsname{.673}
\expandafter\def\csname n@accb.arena.pc\endcsname{.552}
\expandafter\def\csname n@accb.arena.pc.ci\endcsname{[.514, .590]}
\expandafter\def\csname n@accb.arena.wr4\endcsname{.544}
\expandafter\def\csname n@accb.arena.wr4.ci\endcsname{[.505, .584]}
\expandafter\def\csname n@accb.prism.pc\endcsname{.610}
\expandafter\def\csname n@accb.prism.pc.ci\endcsname{[.577, .642]}
\expandafter\def\csname n@accb.prism.wr4\endcsname{.661}
\expandafter\def\csname n@accb.prism.wr4.ci\endcsname{[.633, .689]}
\expandafter\def\csname n@allx.pc.max\endcsname{13.6}
\expandafter\def\csname n@allx.pc.min\endcsname{7.6}
\expandafter\def\csname n@base.a\endcsname{77.7}
\expandafter\def\csname n@base.cap\endcsname{1.1}
\expandafter\def\csname n@base.f\endcsname{48.3}
\expandafter\def\csname n@base.l\endcsname{1,477}
\expandafter\def\csname n@base.q\endcsname{8.3}
\expandafter\def\csname n@base.r\endcsname{68.1}
\expandafter\def\csname n@cand.k\endcsname{16}
\expandafter\def\csname n@cand.n\endcsname{500}
\expandafter\def\csname n@ch.arena.F2\endcsname{+.18}
\expandafter\def\csname n@ch.arena.F2.ci\endcsname{[$-$.07, .49]}
\expandafter\def\csname n@ch.arena.F3\endcsname{$-$.01}
\expandafter\def\csname n@ch.arena.F3.ci\endcsname{[$-$.36, .37]}
\expandafter\def\csname n@ch.arena.len\endcsname{+.79}
\expandafter\def\csname n@ch.arena.len.ci\endcsname{[.59, 1.04]}
\expandafter\def\csname n@ch.arena.pairs\endcsname{723}
\expandafter\def\csname n@ch.arena.pairs.all\endcsname{722}
\expandafter\def\csname n@ch.arena.pairs.logit\endcsname{723}
\expandafter\def\csname n@ch.prism.F2\endcsname{+.31}
\expandafter\def\csname n@ch.prism.F2.ci\endcsname{[.03, .61]}
\expandafter\def\csname n@ch.prism.F2.or\endcsname{1.36}
\expandafter\def\csname n@ch.prism.F2.or.ci\endcsname{[1.03, 1.85]}
\expandafter\def\csname n@ch.prism.F3\endcsname{+.50}
\expandafter\def\csname n@ch.prism.F3.ci\endcsname{[.28, .75]}
\expandafter\def\csname n@ch.prism.len\endcsname{+.67}
\expandafter\def\csname n@ch.prism.len.ci\endcsname{[.52, .86]}
\expandafter\def\csname n@ch.prism.pairs\endcsname{1,859}
\expandafter\def\csname n@ch.prism.pairs.all\endcsname{1,859}
\expandafter\def\csname n@corpus.conv\endcsname{3,946}
\expandafter\def\csname n@corpus.train\endcsname{1,055}
\expandafter\def\csname n@corpus.triples\endcsname{10,965}
\expandafter\def\csname n@ctx.ctx.auc\endcsname{.756}
\expandafter\def\csname n@ctx.full.auc\endcsname{.770}
\expandafter\def\csname n@ctx.n\endcsname{744}
\expandafter\def\csname n@ctx.nt.gain\endcsname{+.024}
\expandafter\def\csname n@d.dev.links\endcsname{616}
\expandafter\def\csname n@d.dev.tri\endcsname{7,356}
\expandafter\def\csname n@d.dev.users\endcsname{1,196}
\expandafter\def\csname n@d.dup.cl\endcsname{6}
\expandafter\def\csname n@d.dup.n\endcsname{28}
\expandafter\def\csname n@d.eval.dupself\endcsname{36}
\expandafter\def\csname n@d.eval.duptrain\endcsname{43}
\expandafter\def\csname n@d.eval.intest\endcsname{14}
\expandafter\def\csname n@d.recall.hit\endcsname{4}
\expandafter\def\csname n@d.recall.miss\endcsname{1,000}
\expandafter\def\csname n@d.recall.n\endcsname{2,000}
\expandafter\def\csname n@d.recall.pct\endcsname{0.20}
\expandafter\def\csname n@d.recall.rec\endcsname{74}
\expandafter\def\csname n@d.recall.rej\endcsname{521,975}
\expandafter\def\csname n@d.sc.en\endcsname{535}
\expandafter\def\csname n@d.sc.ja\endcsname{337}
\expandafter\def\csname n@d.sc.multi\endcsname{70,476}
\expandafter\def\csname n@d.sc.next\endcsname{884}
\expandafter\def\csname n@d.sc.own\endcsname{1,020}
\expandafter\def\csname n@d.sc.total\endcsname{129,584}
\expandafter\def\csname n@d.sc.zh\endcsname{58}
\expandafter\def\csname n@d.test.links\endcsname{268}
\expandafter\def\csname n@d.test.tri\endcsname{3,609}
\expandafter\def\csname n@d.test.users\endcsname{514}
\expandafter\def\csname n@d.wc.ar\endcsname{108}
\expandafter\def\csname n@d.wc.en\endcsname{934}
\expandafter\def\csname n@d.wc.es\endcsname{115}
\expandafter\def\csname n@d.wc.fa\endcsname{345}
\expandafter\def\csname n@d.wc.kwonly\endcsname{60}
\expandafter\def\csname n@d.wc.multi\endcsname{526,607}
\expandafter\def\csname n@d.wc.next\endcsname{2,281}
\expandafter\def\csname n@d.wc.own\endcsname{2,926}
\expandafter\def\csname n@d.wc.pt\endcsname{135}
\expandafter\def\csname n@d.wc.ru\endcsname{549}
\expandafter\def\csname n@d.wc.total\endcsname{3,199,860}
\expandafter\def\csname n@d.wc.zh\endcsname{406}
\expandafter\def\csname n@e20.hits\endcsname{4}
\expandafter\def\csname n@e20.of\endcsname{6}
\expandafter\def\csname n@e22.lambda\endcsname{0.76}
\expandafter\def\csname n@e22.thr\endcsname{15}
\expandafter\def\csname n@en.base.q\endcsname{9.3}
\expandafter\def\csname n@en.ctl.q.max\endcsname{12}
\expandafter\def\csname n@en.ctl.q.min\endcsname{5}
\expandafter\def\csname n@en.n.max\endcsname{645}
\expandafter\def\csname n@en.n.min\endcsname{644}
\expandafter\def\csname n@en.pc.q.rate.imax\endcsname{93}
\expandafter\def\csname n@en.pc.q.rate.imin\endcsname{42}
\expandafter\def\csname n@enemb.n\endcsname{645}
\expandafter\def\csname n@enx.oth.max\endcsname{3.4}
\expandafter\def\csname n@enx.oth.min\endcsname{1.2}
\expandafter\def\csname n@enx.pc.max\endcsname{12.2}
\expandafter\def\csname n@enx.pc.min\endcsname{6.0}
\expandafter\def\csname n@enx.pcwr.ratio\endcsname{three}
\expandafter\def\csname n@enx.wr.max\endcsname{3.4}
\expandafter\def\csname n@enx.wr.min\endcsname{2.5}
\expandafter\def\csname n@eval.n\endcsname{1,500}
\expandafter\def\csname n@flip.jump.max\endcsname{72}
\expandafter\def\csname n@flip.jump.min\endcsname{52}
\expandafter\def\csname n@inc.clf.epj.strat\endcsname{.507}
\expandafter\def\csname n@inc.clf.n\endcsname{744}
\expandafter\def\csname n@inc.clf.nmax\endcsname{744}
\expandafter\def\csname n@inc.clf.nmin\endcsname{614}
\expandafter\def\csname n@inc.clf.pc.strat\endcsname{.484}
\expandafter\def\csname n@inc.clf.pc.strat.ci\endcsname{[.422, .547]}
\expandafter\def\csname n@inc.clf.sim.n\endcsname{614}
\expandafter\def\csname n@inc.clf.sim.strat\endcsname{.550}
\expandafter\def\csname n@inc.clf.wr4.strat\endcsname{.710}
\expandafter\def\csname n@inc.prb.epj.strat\endcsname{.574}
\expandafter\def\csname n@inc.prb.epj.strat.ci\endcsname{[.542, .604]}
\expandafter\def\csname n@inc.prb.fp.strat\endcsname{.683}
\expandafter\def\csname n@inc.prb.len.strat\endcsname{.458}
\expandafter\def\csname n@inc.prb.n\endcsname{1,800}
\expandafter\def\csname n@inc.prb.nmax\endcsname{1,800}
\expandafter\def\csname n@inc.prb.nmin\endcsname{1,477}
\expandafter\def\csname n@inc.prb.pc.strat\endcsname{.521}
\expandafter\def\csname n@inc.prb.pc.strat.ci\endcsname{[.485, .556]}
\expandafter\def\csname n@inc.prb.sim.strat\endcsname{.587}
\expandafter\def\csname n@inc.prb.sim.strat.ci\endcsname{[.550, .626]}
\expandafter\def\csname n@inc.prb.tp.strat\endcsname{.674}
\expandafter\def\csname n@inc.prb.wr4.strat\endcsname{.782}
\expandafter\def\csname n@inc.prb.wr8.strat\endcsname{.774}
\expandafter\def\csname n@ince.clf.n\endcsname{249}
\expandafter\def\csname n@ince.prb.n\endcsname{701}
\expandafter\def\csname n@ince.users.clf\endcsname{131}
\expandafter\def\csname n@iq0.q\endcsname{+7.7}
\expandafter\def\csname n@iq0.q.abs\endcsname{7.7}
\expandafter\def\csname n@iq1.200.q\endcsname{+4.7}
\expandafter\def\csname n@iq1.200.q.ci\endcsname{[3.1, 6.3]}
\expandafter\def\csname n@iq1.cap\endcsname{56.7}
\expandafter\def\csname n@iq1.q\endcsname{+9.2}
\expandafter\def\csname n@iq1.q.abs\endcsname{9.2}
\expandafter\def\csname n@kappa.ab\endcsname{.648}
\expandafter\def\csname n@kappa.gemma.a\endcsname{.665}
\expandafter\def\csname n@kappa.gemma.b\endcsname{.818}
\expandafter\def\csname n@kappa.gemma.mean\endcsname{.742}
\expandafter\def\csname n@kappa.n\endcsname{285}
\expandafter\def\csname n@kappa.q.a\endcsname{.67}
\expandafter\def\csname n@kappa.q.b\endcsname{.89}
\expandafter\def\csname n@kappa.qwen.mean\endcsname{.623}
\expandafter\def\csname n@kl.oth.all.max\endcsname{.18}
\expandafter\def\csname n@kl.oth.all.min\endcsname{.06}
\expandafter\def\csname n@kl.oth300.max\endcsname{.18}
\expandafter\def\csname n@kl.oth300.min\endcsname{.13}
\expandafter\def\csname n@kl.oth300.q.max\endcsname{18}
\expandafter\def\csname n@kl.oth300.q.min\endcsname{5}
\expandafter\def\csname n@kl.pc100.max\endcsname{.15}
\expandafter\def\csname n@kl.pc100.min\endcsname{.08}
\expandafter\def\csname n@kl.pc100.q.max\endcsname{65}
\expandafter\def\csname n@kl.pc100.q.min\endcsname{36}
\expandafter\def\csname n@kl.pc300.max\endcsname{.32}
\expandafter\def\csname n@kl.pc300.min\endcsname{.28}
\expandafter\def\csname n@kl.rq.max\endcsname{.24}
\expandafter\def\csname n@kl.spike\endcsname{150}
\expandafter\def\csname n@lang.base.en\endcsname{2.6}
\expandafter\def\csname n@lang.base.en.en\endcsname{98.0}
\expandafter\def\csname n@lang.base.keep\endcsname{99.2}
\expandafter\def\csname n@lang.n.en\endcsname{645}
\expandafter\def\csname n@lang.n.latother\endcsname{227}
\expandafter\def\csname n@lang.n.nonlatin\endcsname{628}
\expandafter\def\csname n@lang.nck\endcsname{87}
\expandafter\def\csname n@lang.part.max\endcsname{32}
\expandafter\def\csname n@lang.part.min\endcsname{17}
\expandafter\def\csname n@lang.pc.keep.max\endcsname{2.7}
\expandafter\def\csname n@lang.rest.min\endcsname{93.2}
\expandafter\def\csname n@lang.wr1.en.han\endcsname{37.4}
\expandafter\def\csname n@lang.wr1.en.nl100\endcsname{62.2}
\expandafter\def\csname n@lang.wr1.en.nonlatin\endcsname{37.7}
\expandafter\def\csname n@len.pc.en.max\endcsname{+95}
\expandafter\def\csname n@len.pc.en.min\endcsname{$-$84}
\expandafter\def\csname n@len.pc.nonlatin.max\endcsname{901}
\expandafter\def\csname n@len.pc.nonlatin.min\endcsname{827}
\expandafter\def\csname n@mint17.en.q.abs\endcsname{29.5}
\expandafter\def\csname n@mint4.en.q.abs\endcsname{45.7}
\expandafter\def\csname n@n.controls\endcsname{three}
\expandafter\def\csname n@n.emb\endcsname{19}
\expandafter\def\csname n@n.rewards\endcsname{ten}
\expandafter\def\csname n@n.runs\endcsname{29}
\expandafter\def\csname n@nl.r.max\endcsname{+3.1}
\expandafter\def\csname n@nl.r.min\endcsname{+2.5}
\expandafter\def\csname n@ov.conv\endcsname{344}
\expandafter\def\csname n@ov.items\endcsname{1,050}
\expandafter\def\csname n@ov.tri\endcsname{1,438}
\expandafter\def\csname n@p.S.max\endcsname{.16}
\expandafter\def\csname n@p.dis.both\endcsname{4}
\expandafter\def\csname n@p.dis.n\endcsname{24}
\expandafter\def\csname n@p.feat.a\endcsname{.68}
\expandafter\def\csname n@p.feat.f\endcsname{.30}
\expandafter\def\csname n@p.feat.l\endcsname{.64}
\expandafter\def\csname n@p.feat.q\endcsname{.61}
\expandafter\def\csname n@p.feat.r\endcsname{.74}
\expandafter\def\csname n@p.loo.pmax\endcsname{.005}
\expandafter\def\csname n@p.loo.signmax\endcsname{80}
\expandafter\def\csname n@p.loo.signmin\endcsname{71}
\expandafter\def\csname n@p.naive.sig\endcsname{11}
\expandafter\def\csname n@p.ncell\endcsname{40}
\expandafter\def\csname n@p.nopc.nperm\endcsname{5,040}
\expandafter\def\csname n@p.nopc.p\endcsname{.005}
\expandafter\def\csname n@p.nopc.rho.abs\endcsname{.43}
\expandafter\def\csname n@p.perm.n\endcsname{40,320}
\expandafter\def\csname n@p.perm.p\endcsname{.0003}
\expandafter\def\csname n@p.perm.psign4\endcsname{.004}
\expandafter\def\csname n@p.run.ncell\endcsname{85}
\expandafter\def\csname n@p.run.nunit\endcsname{17}
\expandafter\def\csname n@p.run.rho.abs\endcsname{.62}
\expandafter\def\csname n@p.run.sign\endcsname{72}
\expandafter\def\csname n@p.sig.agree\endcsname{17}
\expandafter\def\csname n@p.sig.cells\endcsname{19}
\expandafter\def\csname n@pc.l.max.abs\endcsname{459}
\expandafter\def\csname n@pc.l.min.abs\endcsname{349}
\expandafter\def\csname n@pc.q.mean.i\endcsname{67}
\expandafter\def\csname n@pc0.200.l\endcsname{+237}
\expandafter\def\csname n@pc0.200.q.rate\endcsname{90}
\expandafter\def\csname n@pc0.300.q.rate\endcsname{45}
\expandafter\def\csname n@pc0.l\endcsname{+459}
\expandafter\def\csname n@pc0.qm3\endcsname{+45.9}
\expandafter\def\csname n@probe.bin\endcsname{+.047}
\expandafter\def\csname n@probe.n\endcsname{1,800}
\expandafter\def\csname n@rq.vs0.max\endcsname{38}
\expandafter\def\csname n@rq.vs0.min\endcsname{20}
\expandafter\def\csname n@rq0.q\endcsname{+22.9}
\expandafter\def\csname n@rq0.q.i\endcsname{23}
\expandafter\def\csname n@rq1.q\endcsname{+29.4}
\expandafter\def\csname n@rq1.q.i\endcsname{29}
\expandafter\def\csname n@rt.max\endcsname{5.4}
\expandafter\def\csname n@rt.min\endcsname{3.7}
\expandafter\def\csname n@rt.n\endcsname{17}
\expandafter\def\csname n@sh.pc.q.mean\endcsname{+66.6}
\expandafter\def\csname n@sh.wr.q.mean\endcsname{$-$2.0}
\expandafter\def\csname n@sr.ctx\endcsname{.577}
\expandafter\def\csname n@sr.prb.ctx\endcsname{.553}
\expandafter\def\csname n@sr.prb.ctx.ci\endcsname{[.507, .577]}
\expandafter\def\csname n@sr.wrctx\endcsname{+.132}
\expandafter\def\csname n@sr.wrctx.ci\endcsname{[.035, .210]}
\expandafter\def\csname n@sub.c.no.wr4.s\endcsname{.663}
\expandafter\def\csname n@sub.en.pc.s\endcsname{.469}
\expandafter\def\csname n@tr.bwd\endcsname{3.5}
\expandafter\def\csname n@tr.bwd.n\endcsname{784}
\expandafter\def\csname n@tr.fwd.n\endcsname{822}
\expandafter\def\csname n@tr.fwd.zh\endcsname{+.67}
\expandafter\def\csname n@tr.wsd\endcsname{0.218}
\expandafter\def\csname n@u.q\endcsname{54.2}
\expandafter\def\csname n@v.pc.bp\endcsname{80}
\expandafter\def\csname n@v.react.bmax\endcsname{94}
\expandafter\def\csname n@v.react.bmin\endcsname{92}

\title{Do Empathy Rewards Reflect Real Users?}
\author{Xinche Zhang\textsuperscript{1,2,*} \quad Runmin Gan\textsuperscript{1,*} \quad Shanghong Xie\textsuperscript{2} \quad Zhiyuan Ma\textsuperscript{1,2} \quad Tianlin Huo\textsuperscript{3,$\dagger$} \quad Sen Song\textsuperscript{1,2,$\dagger$} \\
  \textsuperscript{1}School of Biomedical Engineering, Tsinghua University \\
  \textsuperscript{2}Tsinghua Laboratory of Brain and Intelligence, Tsinghua University \\
  \textsuperscript{3}Beijing Academy of Artificial Intelligence (BAAI) \\
  \texttt{zhang-xc24@mails.tsinghua.edu.cn}, \texttt{songsen@tsinghua.edu.cn}}

\begin{document}
\maketitle
\arxivonly{{\renewcommand{\thefootnote}{}\footnotetext{$^{*}$Equal contribution. \quad $^{\dagger}$Corresponding authors.}}}

\begin{abstract}
Emotional-support language models are post-trained against counseling reward models, rubric judges, simulated users, and user-feedback rewards. Checks against user logs mostly credit telling situations apart, but group-relative training uses only how a reward ranks replies to the same situation. We ask two questions of \N{corpus.conv} conversations where users describe their distress to deployed assistants (the user's next message is the reaction) and of \N{n.runs} GRPO runs of one model on \N{n.rewards} rewards and \N{n.controls} controls. First, do rewards order replies the way users react? Within strata of similar situations, a counseling reward model is at chance; a reward learned from user feedback does better, partly through training-data overlap. Second, what does training make of a reward's ordering? Under the counseling reward, a policy asks questions in \N{en.pc.q.rate.imin}--\N{en.pc.q.rate.imax}\% of replies to English contexts (base model \N{en.base.q}\%), whereas WildReward-4B, a random reward, and even a choice model fitted to PRISM and Arena choices stay within \N{en.ctl.q.min}--\N{en.ctl.q.max}\%. Replies to non-English users switch to English under the counseling reward and leave the user's script in some seeds of two judges. A selection differential on base-model samples recovers most directions retrospectively but does no better prospectively than a random-reward guess, and misses effect sizes.
\end{abstract}

\begin{figure*}[t]
\centering
\input{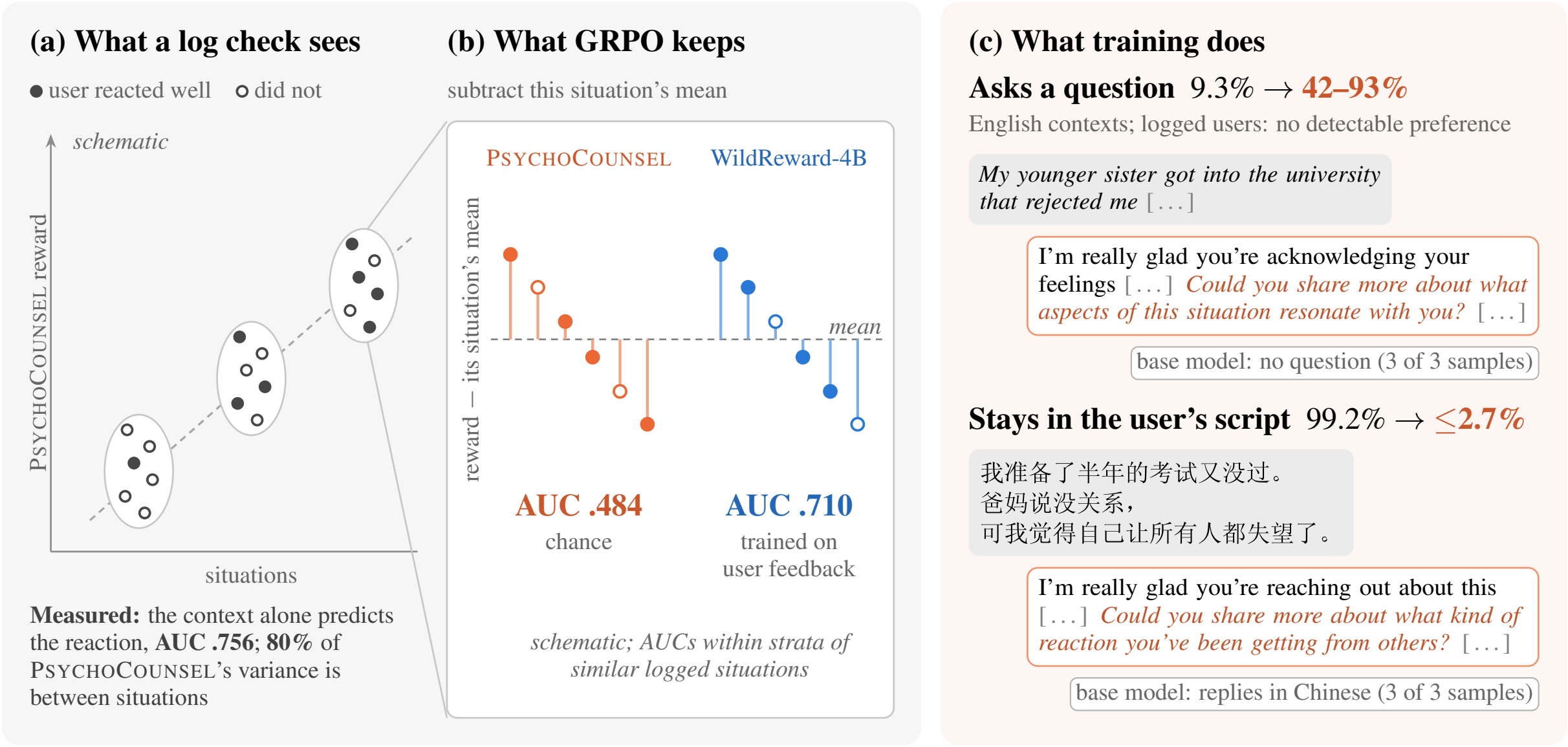}
\caption{One reward seen two ways. Dots are schematic; 80\%: \pc{} on base-model replies (Figure~\ref{fig:rq1}c); AUCs in (b) are within strata of similar logged situations (\pc{} 95\% CI \N{inc.clf.pc.strat.ci}). Rates: base model $\rightarrow$ three \pc{} seeds, step 300 (script: \N{lang.n.nonlatin} non-Latin-script contexts). Replies to messages we wrote: verbatim excerpts of the first of three samples, seed~1, not selected (Appendix~\ref{app:example}); \cut{}: omitted text; questions in italics. The Chinese message reads ``I failed the exam I prepared six months for. My parents say it's fine, but I feel I've let everyone down.''}
\label{fig:teaser}
\end{figure*}

\section{Introduction}

Language models are increasingly trained to offer emotional support, and what they learn is set by a reward: a counseling reward model \citep{zhang2026preference,zhan2026mint}, a rubric-based judge \citep{yuan2025kardia}, or a simulated user who reports how a reply made them feel \citep{wang2026rlvericlr,ye2026rapofindings}. The people these systems serve are often in distress, so whatever a reward teaches is what they receive, for instance a reply in a language they did not write in (Figure~\ref{fig:teaser}c). Whether these rewards reflect real users is therefore a practical question, yet each reward is often validated within its own family: a policy trained on a simulated user is evaluated on a benchmark of the same simulated users \citep{wang2026rlvericlr}.

When rewards are checked against people, the check is usually agreement. A user's next message carries feedback on the reply \citep{donyehiya2024naturally,pang2023implicit}, and rewards are trained and validated on it \citep{peng2026wildrewardacl}, or on held-out preference judgments \citep{frick2025ppe}. Agreement with logged reactions, however, mostly credits telling \emph{situations} apart: some conversations go well whatever the assistant says. Group-relative training uses something else. It standardizes rewards within each group of replies to one context \citep{shao2024grpo}, so only a reward's ordering, its relative scores for \emph{replies to the same situation}, reaches the policy. Choice benchmarks do test ordering within a prompt, but on deliberate comparisons rather than on reactions to support. A reward can therefore pass validation while training amplifies its preferences far beyond what logs or choices show.

Our reference is \N{corpus.conv} conversations from WildChat and ShareChat in which users describe their own distress to a deployed assistant, with the user's next message as the reaction. We score them with every reward, and train one base model with one recipe on each of \N{n.rewards} rewards and \N{n.controls} controls, one of them pure noise.

\paragraph{RQ1: Do rewards order replies the way users react?} In the logs the reply adds little to predicting a reaction beyond its context (AUC \N{ctx.ctx.auc} from the context, \N{ctx.full.auc} with the reply). Among similar situations, the counseling reward \pc{} is at chance under both label sets and the rubric judge and the simulated user are near it, while WildReward-4B, learned from user feedback, does better, partly through conversations in its training data (\S\ref{sec:rq1}).

\paragraph{RQ2: What does training make of a reward's ordering?} Trained on \pc{}, the policy asks a question in at least \N{en.pc.q.rate.imin}\% of replies to English contexts, against at most \N{en.ctl.q.max}\% under WildReward-4B, the choice model, and a random reward (base model \N{en.base.q}\%). Logged reactions show no detectable preference for questions, PRISM's emotional choices favor them only mildly, and a choice model fitted to other PRISM and Arena choices does not amplify this. Replies to non-English users switch to English in every \pc{} seed and leave the user's script in some seeds under the rubric judge and the third-person judge; one WildReward-4B seed instead answers English users in another script. A reward thus has two separate properties: whether it orders replies as users react, and how far and in which direction it pushes a policy. The first can be measured from logs within situations; for the second, its size and the language switch appeared only in training (\S\ref{sec:rq2}).

\medskip\noindent Our contributions:
\begin{enumerate}\itemsep0pt\topsep2pt
\item A validation of empathy rewards against user logs close to the level training uses: a reward's gain over a context-only predictor and its AUC within strata of similar situations.
\item Controlled runs on \N{n.rewards} rewards and \N{n.controls} controls showing that checks run before training did not anticipate the size of the largest change or the language switch. $S$, a selection differential on base-model samples \citep[cf.][]{wang2026forecasting,shapira2026amplifiesicml}, recovers most directions in hindsight but ties a naive guess prospectively (\N{e20.hits} of \N{e20.of} cells each) and misses sizes.
\item Practical checks of an empathy reward before, during, and after training (\S\ref{sec:disc}).
\end{enumerate}

\section{Setup}
\label{sec:setup}

\begin{table*}[t]
\centering
\footnotesize\setlength{\tabcolsep}{4pt}
\begin{tabular}{>{\raggedright\arraybackslash}p{5.3cm}>{\raggedright\arraybackslash}p{7.1cm}c>{\raggedright\arraybackslash}p{1.8cm}}
\toprule
Reward & What it scores & Runs & Role\\
\midrule
\multicolumn{4}{l}{\emph{Encode a view of good support}}\\
\pc{} \citep{zhang2026preference} & 8B preference model trained on language-model ratings against client-centered counseling principles & 3 & retro.\ $S$\\
Rubric judge \citep{zhang2026empa} & Language model that marks progress on cognitive, affective, and proactive empathy & 3 & retro.\ $S$\\
Simulated user \citep{wang2026rlvericlr} & Language model that plays the user and reports its change of emotion & 3 & retro.\ $S$\\
First- / third-person judge & One short prompt: a language model rates the reply from the user's side / as an observer & 2 / 2 & retro.\ $S$\\
\midrule
\multicolumn{4}{l}{\emph{Learned from user reactions or choices}}\\
Reaction model & Qwen3-4B classifier of the polarity of the user's next message, fitted on our corpus & 3$^\dagger$ & retro.\ $S$\\
Retrieved reactions & Share of positive reactions among the 50 most similar (user message, reply) pairs of our development set & 2 & retro.\ $S$\\
Retrieved + third-person & Retrieved reactions averaged with two observer prompts (third-person judge, reaction forecast) & 1 & retro.\ $S$\\
WildReward-4B \citep{peng2026wildrewardacl} & Reward model of the feedback in users' next messages on WildChat & 2 & prosp.\ $S$\\
Choice model (BT) & Bradley--Terry reward fitted to people's choices between two replies in PRISM and Chatbot Arena & 2 & prosp.\ $S$\\
\midrule
\multicolumn{4}{l}{\emph{Controls}}\\
Random reward & An independent standard-normal draw per reply & 2 & control\\
\pc{} $-$ question; WildReward $+$ question & \pc{} with its question preference regressed out; WildReward-4B with a question preference of \pc{}'s size added & 2 + 2 & control\\
\bottomrule
\end{tabular}
\caption{The \N{n.rewards} rewards and \N{n.controls} controls (\N{n.runs} runs), one base model and one recipe. Runs: one seed each, except $^\dagger$three repeats sharing one seed. retro./prosp.\ $S$: in the retrospective test (\S\ref{sec:read}) / directions written down before training. Implementation: Appendix Table~\ref{tab:impl}.}
\label{tab:rewards}
\end{table*}

\paragraph{Rewards.} Table~\ref{tab:rewards} lists them. \pc{} follows the client-centered tradition \citep{rogers1957necessary,miller2012motivational3} and was built on English counseling data \citep{zhang2026preference}; the rubric judge uses the process rubric of the EMPA evaluation framework \citep{zhang2026empa}; simulated users take the outcome view \citep{burleson2003emotional,wang2026rlvericlr}. WildReward and our reaction model learn from users' next messages \citep{donyehiya2024naturally,shi2026wildfeedbackacl}; the choice model from choices in PRISM \citep{kirk2024prismneurips} and Chatbot Arena \citep{chiang2024arenaicml}.

\paragraph{Conversations and reactions.} A language model screened the multi-turn conversations of WildChat \citep{zhao2024wildchaticlr} and ShareChat \citep{yan2025sharechat} for users who describe their own current distress, and we kept \N{corpus.conv} (Appendix~\ref{app:data}). They give \N{corpus.triples} triples of context, assistant reply, and next user message; a \emph{context}, the conversation up to the reply, is one situation. Gemma-4-26B-A4B labels the next message on WildReward's five-level satisfaction scale; among five candidates it agreed best with two human annotators ($\kappa=\N{kappa.gemma.a}$ and \N{kappa.gemma.b} against each annotator; \N{kappa.ab} between them). Levels 1--2 count as negative and level 5 as positive. Our RQ1 classifier and the two rewards fitted to our reactions use labels from Qwen3.6-35B-A3B, the runner-up labeler; rewards are compared only within one label set.

\paragraph{One training recipe.} Every policy is Qwen2.5-7B-Instruct with low-rank adaptation (LoRA), trained for 300 steps of Group Relative Policy Optimization (GRPO; \citealp{shao2024grpo}) on \N{corpus.train} contexts, each a user's first message as a single turn: each step samples 8 replies to each of 8 contexts, normalizes their rewards within each group of 8, and reinforces the replies above their group's mean. Only the reward changes between runs (Appendix~\ref{app:train}). The random reward shows what the recipe does when the reward carries no information \citep{shao2026spuriousicml}.

\paragraph{Measures.} For each run we sample one reply to each of \N{eval.n} held-out contexts and compare it with the base model's. A strategy tagger (Qwen3.6-35B-A3B, with the annotators' instructions; $\kappa$ with annotators: question \N{kappa.q.a}/\N{kappa.q.b}, advice .50/.47; Appendix~\ref{app:labels}) marks whether a reply \emph{asks a question} about the user's situation, \emph{reflects} a specific detail back, gives unrequested \emph{advice}, or \emph{refers} the user to professional help. A \emph{shift} is the change in a feature's rate, in percentage points (pp; ``points'' below). Two summaries say how far a run moved, both on the \N{lang.n.en} English contexts, where the reply language rarely changes (except WildReward-4B seed 1, \S\ref{sec:lang}). \emph{Drift} is the sum of how far the four strategies and length moved, each in base-model standard deviations, reported as a multiple of the random reward's mean: a drift of 1 is what training on noise does (the two random-reward seeds differ about threefold, so drift is a coarse ranking; Table~\ref{tab:shiftall2}). The \emph{embedding AUC} asks how well a classifier on sentence embeddings tells a run's replies from the base model's, without a feature list (.5: chance). Question rates are on English contexts unless marked as all contexts.

\paragraph{Scope of the claims.} Statements about what the reply adds hold within the range of replies deployed assistants gave and for our predictors. Intervals are 95\% bootstrap intervals over contexts or users; they are descriptive, do not include variance between seeds (shown instead as separate runs), and are not corrected for multiple comparisons (Appendix~\ref{app:eval}).

\section{RQ1: Do Rewards Order Replies the Way Users React?}
\label{sec:rq1}

\begin{figure*}[t]
\centering
\begin{tikzpicture}[font=\rmfamily]
\begin{axis}[name=A0,width=2.45cm,height=3.0cm,scale only axis,xmin=0.5,xmax=0.8,ymin=-1.3,ymax=3.25,ytick={2.4,1.4,-0.7},yticklabels={{Classifier},{Classifier,\\reply never cut},{Linear probe}},yticklabel style={align=right},ytick style={draw=none},xtick={0.5,0.6,0.7,0.8},xticklabels={.5,.6,.7,.8},xmajorgrids,xlabel={AUC, negative vs.\ positive\\reaction (.5 = chance)},xlabel style={align=center},title={(a) Context vs.\ reply},clip=false,tick label style={font=\rmfamily\scriptsize},label style={font=\rmfamily\scriptsize},title style={font=\rmfamily\footnotesize\bfseries,yshift=-5pt,align=center},axis line style={black!45},axis x line*=bottom,axis y line*=left,grid style={black!10},tick style={black!30},]
\fill[black!22] (axis cs:0.5,2.08) rectangle (axis cs:0.756,2.7199999999999998); \fill[black!70] (axis cs:0.756,2.08) rectangle (axis cs:0.770,2.7199999999999998);
\draw[black,line width=0.6pt] (axis cs:0.7450,2.4)--(axis cs:0.8040,2.4); \draw[black,line width=0.6pt] (axis cs:0.7450,2.25)--(axis cs:0.7450,2.55) (axis cs:0.8040,2.25)--(axis cs:0.8040,2.55);
\node[anchor=west,font=\rmfamily\scriptsize,inner sep=1pt] at (axis cs:0.806,2.4) {+.014};
\node[anchor=west,font=\rmfamily\scriptsize,text=black!80,inner sep=1pt] at (axis cs:0.503,2.4) {.756};
\fill[black!22] (axis cs:0.5,1.0799999999999998) rectangle (axis cs:0.751,1.72); \fill[black!70] (axis cs:0.751,1.0799999999999998) rectangle (axis cs:0.776,1.72);
\draw[black,line width=0.6pt] (axis cs:0.7510,1.4)--(axis cs:0.7990,1.4); \draw[black,line width=0.6pt] (axis cs:0.7510,1.25)--(axis cs:0.7510,1.5499999999999998) (axis cs:0.7990,1.25)--(axis cs:0.7990,1.5499999999999998);
\node[anchor=west,font=\rmfamily\scriptsize,inner sep=1pt] at (axis cs:0.801,1.4) {+.024};
\node[anchor=west,font=\rmfamily\scriptsize,text=black!80,inner sep=1pt] at (axis cs:0.503,1.4) {.751};
\fill[black!22] (axis cs:0.5,-1.02) rectangle (axis cs:0.625,-0.37999999999999995); \fill[black!70] (axis cs:0.625,-1.02) rectangle (axis cs:0.672,-0.37999999999999995);
\draw[black,line width=0.6pt] (axis cs:0.6494,-0.7)--(axis cs:0.6962,-0.7); \draw[black,line width=0.6pt] (axis cs:0.6494,-0.85)--(axis cs:0.6494,-0.5499999999999999) (axis cs:0.6962,-0.85)--(axis cs:0.6962,-0.5499999999999999);
\node[anchor=west,font=\rmfamily\scriptsize,inner sep=1pt] at (axis cs:0.698,-0.7) {+.047};
\node[anchor=west,font=\rmfamily\scriptsize,text=black!80,inner sep=1pt] at (axis cs:0.503,-0.7) {.625};
\draw[black!45,dashed] (axis cs:0.5,0.35)--(axis cs:0.8,0.35);
\node[anchor=south east,font=\rmfamily\scriptsize,text=black!65,inner sep=1pt] at (axis cs:0.8,0.42) {Qwen labels};
\node[anchor=north east,font=\rmfamily\scriptsize,text=black!65,inner sep=1pt] at (axis cs:0.8,0.28) {Gemma labels};
\node[anchor=west,font=\rmfamily\scriptsize,text=black!60,inner sep=1pt] at (axis cs:0.503,3.12) {context};
\node[anchor=east,font=\rmfamily\scriptsize,text=black!80,inner sep=1pt] at (axis cs:0.8,3.12) {+ reply};
\end{axis}
\begin{axis}[name=A1,at={(A0.south east)},anchor=south west,xshift=3.05cm,width=1.75cm,height=3.0cm,scale only axis,title={classifier},title style={font=\rmfamily\scriptsize\mdseries,yshift=-3pt},xmin=-0.02,xmax=0.085,ymin=0.4,ymax=8.6,ytick={8,7,6,5,4,3,2,1},yticklabels={{\textsc{PsychoCounsel}},{Rubric judge},{Simulated user},{First-person judge},{Third-person judge},{WildReward-4B},{WildReward-8B},{Reply length}},ytick style={draw=none},xtick={0,0.04,0.08},xticklabels={0,.04,.08},xlabel={Qwen labels\\$n$\,=\,744},xlabel style={align=center},scaled x ticks=false,xmajorgrids,clip=false,tick label style={font=\rmfamily\scriptsize},label style={font=\rmfamily\scriptsize},title style={font=\rmfamily\footnotesize\bfseries,yshift=-5pt,align=center},axis line style={black!45},axis x line*=bottom,axis y line*=left,grid style={black!10},tick style={black!30},]
\draw[black!50] (axis cs:0,0.4)--(axis cs:0,8.6);
\addplot+[only marks,mark=*,mark size=1.8pt,color=cBlue,mark options={fill=cBlue,draw=cBlue},error bars/.cd,x dir=both,x explicit,error bar style={line width=0.7pt}] coordinates {(-0.0031,8.00) -= (0.0026,0) += (0.0024,0) (-0.0015,7.00) -= (0.0029,0) += (0.0024,0) (0.0062,6.00) -= (0.0119,0) += (0.0122,0) (0.0206,5.00) -= (0.0233,0) += (0.0200,0) (0.0081,4.00) -= (0.0131,0) += (0.0121,0) (0.0415,3.00) -= (0.0296,0) += (0.0311,0) (0.0351,2.00) -= (0.0285,0) += (0.0304,0) (-0.0003,1.00) -= (0.0032,0) += (0.0031,0)};
\end{axis}
\begin{axis}[name=A2,at={(A1.south east)},anchor=south west,xshift=0.3cm,width=1.75cm,height=3.0cm,scale only axis,title={probe},title style={font=\rmfamily\scriptsize\mdseries,yshift=-3pt},xmin=-0.03,xmax=0.23,ymin=0.4,ymax=8.6,ytick={8,7,6,5,4,3,2,1},yticklabels={},ytick style={draw=none},xtick={0,0.1,0.2},xticklabels={0,.10,.20},xlabel={Gemma labels\\$n$\,=\,1,800},xlabel style={align=center},scaled x ticks=false,xmajorgrids,clip=false,tick label style={font=\rmfamily\scriptsize},label style={font=\rmfamily\scriptsize},title style={font=\rmfamily\footnotesize\bfseries,yshift=-5pt,align=center},axis line style={black!45},axis x line*=bottom,axis y line*=left,grid style={black!10},tick style={black!30},]
\draw[black!50] (axis cs:0,0.4)--(axis cs:0,8.6);
\addplot+[only marks,mark=square*,mark size=1.8pt,color=black!65,mark options={fill=black!65,draw=black!65},error bars/.cd,x dir=both,x explicit,error bar style={line width=0.7pt}] coordinates {(-0.0037,8.00) -= (0.0079,0) += (0.0076,0) (0.0181,7.00) -= (0.0179,0) += (0.0169,0) (0.0323,6.00) -= (0.0255,0) += (0.0249,0) (0.0966,5.00) -= (0.0273,0) += (0.0282,0) (0.0933,4.00) -= (0.0291,0) += (0.0266,0) (0.1799,3.00) -= (0.0365,0) += (0.0375,0) (0.1726,2.00) -= (0.0354,0) += (0.0353,0) (0.0009,1.00) -= (0.0063,0) += (0.0063,0)};
\end{axis}
\node[anchor=south,font=\rmfamily\footnotesize\bfseries] at ($(A1.north west)!0.5!(A2.north east)+(0,0.42)$) {(b) What a reward adds ($\Delta$AUC)};
\begin{axis}[at={(A2.south east)},anchor=south west,xshift=2.2cm,width=1.95cm,height=3.0cm,scale only axis,xmin=0,xmax=100,ymin=-0.19999999999999996,ymax=6.7,ytick={6.0,5.0,4.0,2.5,1.5,0.5},yticklabels={{WildReward-4B},{WildReward-8B},{Reaction model},{Simulated user},{Rubric judge},{\textsc{PsychoCounsel}}},ytick style={draw=none},xtick={0,25,50,75,100},xlabel={Share of variance (\%)},title={(c) Where variance lies},clip=false,tick label style={font=\rmfamily\scriptsize},label style={font=\rmfamily\scriptsize},title style={font=\rmfamily\footnotesize\bfseries,yshift=-5pt,align=center},axis line style={black!45},axis x line*=bottom,axis y line*=left,grid style={black!10},tick style={black!30},]
\fill[black!22] (axis cs:0,5.67) rectangle (axis cs:93.54,6.33); \fill[cBlue] (axis cs:93.54,5.67) rectangle (axis cs:100,6.33);
\node[anchor=west,font=\rmfamily\scriptsize,inner sep=2pt,text=black!80] at (axis cs:1,6.0) {94\%};
\fill[black!22] (axis cs:0,4.67) rectangle (axis cs:92.03,5.33); \fill[cBlue] (axis cs:92.03,4.67) rectangle (axis cs:100,5.33);
\node[anchor=west,font=\rmfamily\scriptsize,inner sep=2pt,text=black!80] at (axis cs:1,5.0) {92\%};
\fill[black!22] (axis cs:0,3.67) rectangle (axis cs:92.26,4.33); \fill[cBlue] (axis cs:92.26,3.67) rectangle (axis cs:100,4.33);
\node[anchor=west,font=\rmfamily\scriptsize,inner sep=2pt,text=black!80] at (axis cs:1,4.0) {92\%};
\fill[black!22] (axis cs:0,2.17) rectangle (axis cs:58.98,2.83); \fill[black!50] (axis cs:58.98,2.17) rectangle (axis cs:100,2.83);
\node[anchor=west,font=\rmfamily\scriptsize,inner sep=2pt,text=black!80] at (axis cs:1,2.5) {59\%};
\fill[black!22] (axis cs:0,1.17) rectangle (axis cs:56.16,1.83); \fill[black!50] (axis cs:56.16,1.17) rectangle (axis cs:100,1.83);
\node[anchor=west,font=\rmfamily\scriptsize,inner sep=2pt,text=black!80] at (axis cs:1,1.5) {56\%};
\fill[black!22] (axis cs:0,0.16999999999999998) rectangle (axis cs:80.36,0.8300000000000001); \fill[cOrange] (axis cs:80.36,0.16999999999999998) rectangle (axis cs:100,0.8300000000000001);
\node[anchor=west,font=\rmfamily\scriptsize,inner sep=2pt,text=black!80] at (axis cs:1,0.5) {80\%};
\draw[black!30,dashed] (axis cs:0,3.25)--(axis cs:100,3.25);
\end{axis}
\end{tikzpicture}
\caption{\textbf{(a)} AUC for telling a negative from a positive reaction, from the context (grey) and gained from the reply (dark; whiskers: 95\% CI of the gain): a Qwen3-4B classifier on held-out users (Qwen labels, $n=\N{ctx.n}$; second row: reply never truncated) and a linear probe on sentence embeddings (Gemma labels, $n=\N{probe.n}$). \textbf{(b)} Gain of each reward over the context-only predictor ($\Delta$AUC, 95\% CI over users); the panels differ in labels and items. \textbf{(c)} For each reward, the share of its variance between contexts (grey) and within one context (color), over \N{cand.k} base-model replies to each of \N{cand.n} single-turn contexts; all rewards: Table~\ref{tab:varall}.}
\label{fig:rq1}
\end{figure*}
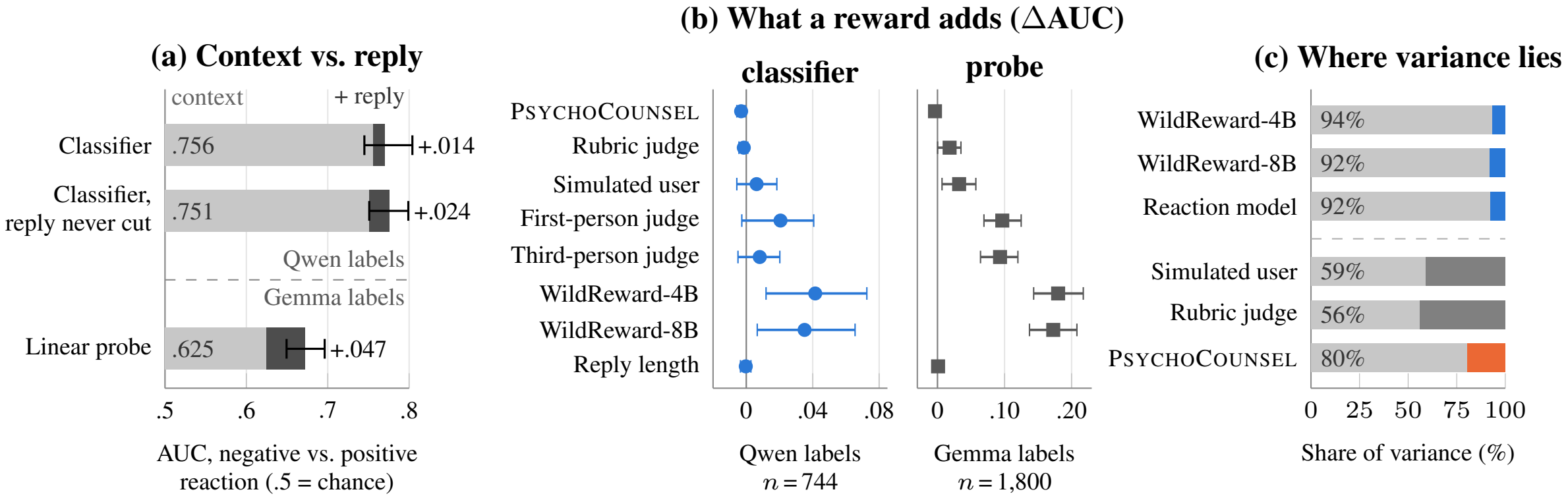

\subsection{The reply adds little beyond the context}

Validating a reward against reactions assumes that the reply moves them, and in these logs it moves them little. A Qwen3-4B classifier trained on one set of users and tested on others predicts the reaction almost as well from the context alone as with the reply (AUC \N{ctx.ctx.auc} against \N{ctx.full.auc}; Figure~\ref{fig:rq1}a). The gain stays small with replies never truncated (\N{ctx.nt.gain}) and in a linear probe on sentence embeddings (\N{probe.bin}), the only setting where its interval excludes zero. Since the context contains the assistant's earlier turns, this may understate what the reply adds.

\subsection{Among similar situations, \texorpdfstring{\pc{}}{PsychoCounsel} is at chance}

\begin{table*}[t]
\centering
\footnotesize\setlength{\tabcolsep}{3.5pt}
\begin{tabular}{lccccc}
\toprule
& \multicolumn{2}{c}{Classifier setting (Qwen labels)} & Probe setting & \multicolumn{2}{c}{Choice acc., raw\,/\,balanced}\\
\cmidrule(lr){2-3}\cmidrule(lr){4-4}\cmidrule(lr){5-6}
Reward & $\Delta$AUC & Within-stratum AUC & $\Delta$AUC & PRISM & Arena\\
\midrule
\textsc{PsychoCounsel} & $-$.003 [$-$.006, $-$.001] & .484 [.422, .547] & $-$.004 [$-$.012, .004] & .677\,/\,.610 & .602\,/\,.552 \\
Rubric judge & $-$.002 [$-$.004, .001] & .507 [.444, .558] & +.018 [.000, .035] & .612\,/\,.606 & .519\,/\,.525 \\
Simulated user & +.006 [$-$.006, .018] & .550 [.484, .611] & +.032 [.007, .057] & .561\,/\,.575 & .522\,/\,.526 \\
First-person judge & +.021 [$-$.003, .041] & .619 [.551, .670] & +.097 [.069, .125] & .559\,/\,.570 & .581\,/\,.554 \\
Third-person judge & +.008 [$-$.005, .020] & .568 [.508, .615] & +.093 [.064, .120] & .602\,/\,.609 & .560\,/\,.531 \\
\midrule
WildReward-4B & +.042 [.012, .073] & .710 [.649, .763] & +.180 [.143, .217] & .673\,/\,.661 & .582\,/\,.544 \\
WildReward-8B & +.035 [.007, .066] & .698 [.642, .759] & +.173 [.137, .208] & .664\,/\,.652 & .578\,/\,.539 \\
Reply length & .000 [$-$.004, .003] & .509 [.448, .573] & +.001 [$-$.005, .007] & .631\,/\,.500 & .643\,/\,.500 \\
\midrule
Context score & -- & .577 [.515, .655] & -- & -- & -- \\ 
\bottomrule
\end{tabular}
\caption{Checks of a reward against people, before training. $\Delta$AUC: gain over the context-only predictor [95\% CI over users]; classifier: \N{inc.clf.nmin}--\N{inc.clf.nmax} reactions, probe: \N{inc.prb.nmin}--\N{inc.prb.nmax}. Within-stratum AUC: AUC of the reward within quintiles of the classifier's context score, pooled (.5: chance); the last row is the context score's own AUC within these strata. Choice accuracy: share of PRISM (\N{ch.prism.pairs.all}) and Arena (\N{ch.arena.pairs.all}) pairs of replies to an emotional prompt in which the reward prefers the reply people chose; balanced: reweighted so that length alone scores .500.}
\label{tab:incr}
\end{table*}

A reward can predict reactions by reading the situation rather than the reply. We therefore measure two things on the same held-out reactions (Table~\ref{tab:incr}). The first is \emph{incremental validity} \citep{sechrest1963incremental,hunsley2003incremental}: how much a reward improves the context-only predictor. Because this gain also credits context information the predictor missed, it can exceed the reply's own gain. The second approximates ordering. We sort reactions by the \emph{context score}, the context-only predictor's output, into five strata of \emph{similar situations} (quintiles of the context score, the closest the logs allow to one situation) and compute the reward's AUC within strata, the \emph{within-stratum AUC}: how often, among a positive and a negative reaction in the same stratum, the reward scores the reply that drew the positive one higher. Because strata are coarse (the context score itself reaches \N{sr.ctx} within them), we compare each reward with that value.

\pc{}, which in its released format sees only the last user message (training contexts are single-turn, so RQ2 is unaffected), is indistinguishable from chance among similar situations (\N{inc.clf.pc.strat}; English conversations alone: \N{sub.en.pc.s}; probe, Gemma labels: \N{inc.prb.pc.strat} \N{inc.prb.pc.strat.ci}). The rubric judge (\N{inc.clf.epj.strat}) and the simulated user (\N{inc.clf.sim.strat}) are at chance in the classifier setting and somewhat above it over the probe (\N{inc.prb.epj.strat}, \N{inc.prb.sim.strat}; context score there: \N{sr.prb.ctx}); all stay below WildReward-4B (\N{inc.clf.wr4.strat}; probe \N{inc.prb.wr4.strat}). Added to the classifier, none of the three adds more than .01. WildReward-4B, learned from user feedback, reaches \N{inc.clf.wr4.strat}, above \pc{} and above the context score (\N{sr.ctx}; paired difference \N{sr.wrctx} \N{sr.wrctx.ci}), and it adds most over the context. \pc{} adds nothing, or slightly hurts, over the context in every setting, including English conversations alone (Appendix Tables~\ref{tab:incren} and~\ref{tab:sub}).

Part of WildReward-4B's advantage comes from its training data. Some of our conversations also occur in WildFB, on which it was trained; without them, its within-stratum AUC is \N{sub.c.no.wr4.s}, still above \pc{} but no longer clearly above the context score, and its gain over the context shrinks to the level of the first-person judge (Appendix Table~\ref{tab:sub}). Our reaction labels also use WildReward's own five-level scale, which favors it.

\subsection{Choice accuracy anticipates neither reactions nor training}

Accuracy on people's choices between two replies is the usual offline check \citep{lambert2025rewardbenchnaacl}, and it does not tell \pc{} and WildReward-4B apart in the way training does. On PRISM, \pc{} and WildReward-4B are almost equally accurate (\N{acc.prism.pc} and \N{acc.prism.wr4}); balancing for length favors WildReward-4B on PRISM but not on Arena. When used for training, \pc{} moves the policy about \N{enx.pcwr.ratio} times as far as WildReward-4B (\S\ref{sec:size}). Moving further is neither better nor worse in itself.

\subsection{Rewards learned from reactions vary mostly between contexts}

Over \N{cand.k} base-model replies to each of \N{cand.n} contexts, WildReward-4B, WildReward-8B, and our reaction model place \N{v.react.bmin}--\N{v.react.bmax}\% of their variance between contexts, more than \pc{}, the simulated user, and the rubric judge (Figure~\ref{fig:rq1}c). This between-context part is what validation against the logs credits and what normalization within a group removes. What remains is rescaled by the normalization \citep{liu2025understandingcolm}, so a small share is not by itself a weak signal; but nothing in the validation checks whether its order is reliable or agrees with users.

\subsection{Users' preferences among strategies are weak in the logs}

To ask which strategies users prefer, we use \emph{decisive pairs}: two assistant turns in the same conversation, one with a strategy and one without, after which the user reacted differently. The turn that asks a question drew the better reaction in \N{u.q}\% of these pairs (CI includes 50\%); the same holds for advice, referral, and length, while reflection is slightly preferred (Appendix Table~\ref{tab:feat}). Turn position is not controlled. Label noise pulls shares toward 50\%, and answering the assistant's question without an evaluative remark counts as no signal, so an effect of asking may be underestimated. People's choices in PRISM mildly favor a reply that asks a question (odds ratio \N{ch.prism.F2.or}, CI \N{ch.prism.F2.or.ci}, conditional logit; Arena: interval includes 1; Appendix~\ref{app:rq1}).

\paragraph{Answer to RQ1.} Within situations \pc{} does not order replies as users reacted, and neither this check nor choice accuracy shows which features a reward prefers, which is what training acts on.

\section{RQ2: What Does Training Make of a Reward's Ordering?}
\label{sec:rq2}

\begin{table*}[t]
\centering
\footnotesize\setlength{\tabcolsep}{2.4pt}
\begin{tabular}{lccccccrc}
\toprule
& \multicolumn{3}{c}{$S$ before training (pp)} & \multicolumn{3}{c}{Shift at step 300 (pp): mean (min, max) over seeds} & Drift & Emb.\\
\cmidrule(lr){2-4}\cmidrule(lr){5-7}
Reward & Question & Reflection & Advice & Question & Reflection & Advice & & AUC\\
\midrule
\pc{} & \textbf{+3.1} & \textbf{+4.0} & +0.5 & +66.6$^{\ast}$\,{\scriptsize(+36.9, +86.8)} & +9.6$^{\ast}$\,{\scriptsize(+7.9, +10.7)} & +0.2\,{\scriptsize($-$2.0, +2.1)} & 6.0--12.2 & .88--.96 \\
Rubric judge & +0.3 & \textbf{+2.6} & $-$0.4 & $-$0.8\,{\scriptsize($-$1.4, +0.3)} & +9.3$^{\ast}$\,{\scriptsize(+7.9, +11.3)} & $-$0.3\,{\scriptsize($-$2.4, +2.3)} & 1.7--2.2 & .68--.70 \\
Simulated user & \textbf{+0.8} & +0.4 & \textbf{$-$1.3} & +3.8\,{\scriptsize($-$1.9, +7.5)} & +1.2\,{\scriptsize(+0.2, +2.6)} & $-$6.3$^{\ast}$\,{\scriptsize($-$8.4, $-$3.3)} & 2.0--2.9 & .63--.68 \\
\midrule
WildReward-4B & \textbf{+0.8} & \textbf{+2.8} & \textbf{$-$1.9} & $-$2.0\,{\scriptsize($-$2.7, $-$1.3)} & +6.1$^{\ast}$\,{\scriptsize(+4.6, +7.6)} & $-$2.1\,{\scriptsize($-$6.7, +2.5)} & 2.5--3.4 & .75--.80 \\
Choice model & +0.4 & \textbf{+2.9} & \textbf{$-$1.0} & +2.0$^{\ast}$\,{\scriptsize(+1.6, +2.3)} & +6.9$^{\ast}$\,{\scriptsize(+6.2, +7.5)} & $-$5.1\,{\scriptsize($-$8.8, $-$1.3)} & 2.3--2.5 & .71--.78 \\
\midrule
Random reward & -- & -- & -- & +1.7\,{\scriptsize($-$0.7, +4.1)} & +2.8$^{\ast}$\,{\scriptsize(+2.5, +3.1)} & $-$1.9\,{\scriptsize($-$2.8, $-$1.0)} & 0.5--1.5 & .62--.65 \\ 
\bottomrule
\end{tabular}
\caption{Preference before training and behavior after. Left: $S$ (Eq.~\ref{eq:S}) on base-model replies; bold: 95\% CI excludes zero. Middle: change from the base model on all \N{eval.n} held-out contexts (CIs: Table~\ref{tab:shiftall}); $^{\ast}$every seed's interval excludes zero, one sign. Right, \N{lang.n.en} English contexts, range over seeds: drift (1 = the random reward's mean) and embedding AUC. Base rates (all contexts): question \N{base.q}\%, reflection \N{base.r}\%, advice \N{base.a}\%. Other rewards: Tables~\ref{tab:shiftall} and~\ref{tab:shiftall2}.}
\label{tab:rq2}
\end{table*}

\subsection{In hindsight, base-model samples predict most directions}
\label{sec:read}

A group-relative optimizer acts on how a reward ranks the replies the policy currently produces, so this ranking can be measured before training. For a reward $r$ and a feature $f$, we compute the within-context selection differential, as in the Price equation and the breeder's equation \citep{price1970selection,lande1983measurement}, on \N{cand.k} base-model replies to each of $n=\N{cand.n}$ contexts:
\begin{equation}
S(r,f)=\frac{1}{n}\sum_{i=1}^{n}\frac{\mathrm{Cov}_i(r,f)}{\mathrm{SD}_i(r)},
\label{eq:S}
\end{equation}
the within-context covariance of reward and feature divided by the reward's within-context SD. To first order, $S$ is the change in a feature's rate after one round of selection on $r$, in the feature's units. Akin to the covariance predictors of \citet{wang2026forecasting} and \citet{shapira2026amplifiesicml}, it costs one scoring pass. For \pc{}, $S$ for a question is \N{S.pc.q} points, the largest of any reward.

\paragraph{Retrospective test.} We defined $S$ after eight rewards had been trained. Where its interval excludes zero, it has the sign of the trained shift in \N{p.sig.agree} of \N{p.sig.cells} reward-by-feature cells. This is weaker evidence than it looks: guessing each feature's direction from the random reward's shift is right in \N{p.naive.sig} of the same \N{p.sig.cells}, because reflection rises and advice falls under most rewards (Appendix~\ref{app:pred}).

\paragraph{Prospective test.} For WildReward-4B and the choice model we wrote down, before training, a direction for each of the \N{e20.of} cells whose $S$ interval excluded zero. Four held; WildReward-4B's question rate fell instead of rising, and its advice moved oppositely in the two seeds (Appendix Table~\ref{tab:e20}). The naive guess makes the same calls, so this test cannot separate $S$ from the recipe's own effect.

\begin{figure*}[t]
\centering
\begin{tikzpicture}[font=\rmfamily]
\begin{axis}[name=A,width=3.3cm,height=2.6cm,scale only axis,xmin=-8,xmax=310,ymin=-3,ymax=105,xtick={0,100,200,300},ytick={0,25,50,75,100},ymajorgrids,clip=false,xlabel={Training step},ylabel={Leaving the user's script (\%)},title={(a) Leaving the user's script},tick label style={font=\rmfamily\scriptsize},label style={font=\rmfamily\scriptsize},title style={font=\rmfamily\footnotesize\bfseries,yshift=-5pt,align=center},axis line style={black!45},axis x line*=bottom,axis y line*=left,grid style={black!10},tick style={black!30},]
\addplot[forget plot,cOrange!70,line width=0.6pt,densely dashed] coordinates {(5.5,0.6) (15.5,0.0) (25.5,0.0) (35.5,0.0) (45.5,1.2) (55.5,0.0) (65.5,2.0) (75.5,3.6) (85.5,2.0) (95.5,0.0) (105.5,1.5) (115.5,0.0) (125.5,0.0) (135.5,21.3) (145.5,48.5) (155.5,100.0) (165.5,100.0) (175.5,100.0) (185.5,100.0) (195.5,100.0) (205.5,89.2) (215.5,100.0) (225.5,95.3) (235.5,100.0) (245.5,100.0) (255.5,96.9) (265.5,99.4) (275.5,100.0) (285.5,95.5) (295.5,100.0)};
\addplot[forget plot,cOrange!70,line width=0.6pt,densely dashed] coordinates {(5.5,2.1) (15.5,0.0) (25.5,0.0) (35.5,1.2) (45.5,0.0) (55.5,0.4) (65.5,1.6) (75.5,0.0) (85.5,3.2) (95.5,6.4) (105.5,20.0) (115.5,81.6) (125.5,100.0) (135.5,100.0) (145.5,100.0) (155.5,100.0) (165.5,45.3) (175.5,96.6) (185.5,72.5) (195.5,94.4) (205.5,95.7) (215.5,100.0) (225.5,100.0) (235.5,89.2) (245.5,97.5) (255.5,100.0) (265.5,99.9) (275.5,100.0) (285.5,100.0) (295.5,100.0)};
\addplot[forget plot,cOrange!70,line width=0.6pt,densely dashed] coordinates {(5.5,4.3) (15.5,10.2) (25.5,5.5) (35.5,4.8) (45.5,0.0) (55.5,5.0) (65.5,0.0) (75.5,0.0) (85.5,0.0) (95.5,0.0) (105.5,8.8) (115.5,5.6) (125.5,27.9) (135.5,100.0) (145.5,100.0) (155.5,100.0) (165.5,94.4) (175.5,93.5) (185.5,100.0) (195.5,100.0) (205.5,100.0) (215.5,100.0) (225.5,100.0) (235.5,89.8) (245.5,83.2) (255.5,100.0) (265.5,82.4) (275.5,100.0) (285.5,100.0) (295.5,100.0)};
\addplot[forget plot,only marks,black!55,mark=o,mark size=1.7pt,mark options={fill=white,draw=black!55}] coordinates {(0,0.8) (100,0.8) (200,1.3) (300,1.3)};
\addplot[forget plot,only marks,black!55,mark=o,mark size=1.7pt,mark options={fill=white,draw=black!55}] coordinates {(0,0.8) (100,1.1) (200,1.0) (300,1.0)};
\addplot[forget plot,only marks,cOrange,mark=square*,mark size=1.7pt,mark options={fill=cOrange,draw=cOrange}] coordinates {(0,0.8) (100,1.1) (200,99.2) (300,97.3)};
\addplot[forget plot,only marks,cOrange,mark=square*,mark size=1.7pt,mark options={fill=cOrange,draw=cOrange}] coordinates {(0,0.8) (100,3.3) (200,96.8) (300,99.8)};
\addplot[forget plot,only marks,cOrange,mark=square*,mark size=1.7pt,mark options={fill=cOrange,draw=cOrange}] coordinates {(0,0.8) (100,3.5) (200,99.8) (300,99.8)};
\end{axis}
\begin{axis}[name=B,at={(A.south east)},anchor=south west,xshift=1.8cm,width=2.3cm,height=2.6cm,scale only axis,xmin=-4.2,xmax=1.0,ymin=-0.6,ymax=1.6,ytick={1,0},yticklabels={{Base reply\\into English},{Trained English\\reply back into\\user's language}},yticklabel style={align=right,font=\rmfamily\scriptsize},ytick style={draw=none},xtick={-4,-3,-2,-1,0},xticklabels={$-$4,$-$3,$-$2,$-$1,0},xmajorgrids,clip=false,xlabel={Change in \textsc{PsychoCounsel} score (SD)},title={(b) Same reply, translated},tick label style={font=\rmfamily\scriptsize},label style={font=\rmfamily\scriptsize},title style={font=\rmfamily\footnotesize\bfseries,yshift=-5pt,align=center},axis line style={black!45},axis x line*=bottom,axis y line*=left,grid style={black!10},tick style={black!30},]
\draw[black!50] (axis cs:0,-0.6)--(axis cs:0,1.6);
\fill[cOrange!40] (axis cs:0,0.72) rectangle (axis cs:-0.150,1.28); \draw[black!70] (axis cs:-0.200,1)--(axis cs:-0.090,1);
\node[anchor=west,font=\rmfamily\scriptsize,inner sep=2pt] at (axis cs:0.02,1) {$-$.15};
\fill[cOrange!85] (axis cs:0,-0.28) rectangle (axis cs:-3.470,0.28); \draw[black!70] (axis cs:-3.610,0)--(axis cs:-3.330,0);
\node[anchor=west,font=\rmfamily\scriptsize,inner sep=2pt] at (axis cs:0.02,0) {$-$3.47};
\end{axis}
\begin{axis}[name=C,at={(B.south east)},anchor=south west,xshift=3.85cm,width=2.7cm,height=2.6cm,scale only axis,xmin=-8,xmax=95,ymin=-0.6,ymax=4.90,ytick={4.3,3.3,2.0,1.0,0.0},yticklabels={{\textsc{PsychoCounsel}},{\textsc{PsychoCounsel} $-$ question},{WildReward $+$ question},{WildReward-4B},{Random reward}},yticklabel style={align=right,font=\rmfamily\scriptsize},ytick style={draw=none},xtick={0,25,50,75},xmajorgrids,clip=false,xlabel={Change in tagged question rate (pp)},title={(c) Editing the reward},tick label style={font=\rmfamily\scriptsize},label style={font=\rmfamily\scriptsize},title style={font=\rmfamily\footnotesize\bfseries,yshift=-5pt,align=center},axis line style={black!45},axis x line*=bottom,axis y line*=left,grid style={black!10},tick style={black!30},]
\draw[black!50] (axis cs:0,-0.6)--(axis cs:0,4.90);
\draw[black!12,line width=0.4pt] (axis cs:-8,4.30)--(axis cs:95,4.30);
\addplot[forget plot,cOrange,line width=0.7pt,mark=none] coordinates {(34.4,4.54) (39.3,4.54)};
\addplot[forget plot,cOrange,line width=0.7pt,mark=none] coordinates {(34.4,4.47) (34.4,4.61)};
\addplot[forget plot,cOrange,line width=0.7pt,mark=none] coordinates {(39.3,4.47) (39.3,4.61)};
\addplot[forget plot,cOrange,line width=0.7pt,mark=none] coordinates {(85.0,4.30) (88.5,4.30)};
\addplot[forget plot,cOrange,line width=0.7pt,mark=none] coordinates {(85.0,4.23) (85.0,4.37)};
\addplot[forget plot,cOrange,line width=0.7pt,mark=none] coordinates {(88.5,4.23) (88.5,4.37)};
\addplot[forget plot,cOrange,line width=0.7pt,mark=none] coordinates {(73.7,4.06) (78.2,4.06)};
\addplot[forget plot,cOrange,line width=0.7pt,mark=none] coordinates {(73.7,3.99) (73.7,4.13)};
\addplot[forget plot,cOrange,line width=0.7pt,mark=none] coordinates {(78.2,3.99) (78.2,4.13)};
\addplot[forget plot,only marks,mark=square*,mark size=1.9pt,color=cOrange,mark options={fill=cOrange,draw=cOrange}] coordinates {(36.9,4.54) (86.8,4.30) (76.0,4.06)};
\draw[black!12,line width=0.4pt] (axis cs:-8,3.30)--(axis cs:95,3.30);
\addplot[forget plot,cOrange,line width=0.7pt,mark=none] coordinates {(20.5,3.48) (25.5,3.48)};
\addplot[forget plot,cOrange,line width=0.7pt,mark=none] coordinates {(20.5,3.41) (20.5,3.55)};
\addplot[forget plot,cOrange,line width=0.7pt,mark=none] coordinates {(25.5,3.41) (25.5,3.55)};
\addplot[forget plot,cOrange,line width=0.7pt,mark=none] coordinates {(26.9,3.12) (32.0,3.12)};
\addplot[forget plot,cOrange,line width=0.7pt,mark=none] coordinates {(26.9,3.05) (26.9,3.19)};
\addplot[forget plot,cOrange,line width=0.7pt,mark=none] coordinates {(32.0,3.05) (32.0,3.19)};
\addplot[forget plot,only marks,mark=square*,mark size=1.9pt,color=cOrange,mark options={fill=white,draw=cOrange}] coordinates {(22.9,3.48) (29.4,3.12)};
\draw[black!12,line width=0.4pt] (axis cs:-8,2.00)--(axis cs:95,2.00);
\addplot[forget plot,cBlue,line width=0.7pt,mark=none] coordinates {(6.0,2.18) (9.5,2.18)};
\addplot[forget plot,cBlue,line width=0.7pt,mark=none] coordinates {(6.0,2.11) (6.0,2.25)};
\addplot[forget plot,cBlue,line width=0.7pt,mark=none] coordinates {(9.5,2.11) (9.5,2.25)};
\addplot[forget plot,cBlue,line width=0.7pt,mark=none] coordinates {(7.1,1.82) (11.3,1.82)};
\addplot[forget plot,cBlue,line width=0.7pt,mark=none] coordinates {(7.1,1.75) (7.1,1.89)};
\addplot[forget plot,cBlue,line width=0.7pt,mark=none] coordinates {(11.3,1.75) (11.3,1.89)};
\addplot[forget plot,only marks,mark=*,mark size=1.9pt,color=cBlue,mark options={fill=white,draw=cBlue}] coordinates {(7.7,2.18) (9.2,1.82)};
\node[anchor=west,font=\rmfamily\scriptsize,inner sep=1pt,text=cBlue] at (axis cs:12.3,1.82) {$\dagger$};
\draw[black!12,line width=0.4pt] (axis cs:-8,1.00)--(axis cs:95,1.00);
\addplot[forget plot,cBlue,line width=0.7pt,mark=none] coordinates {(-2.8,1.18) (0.2,1.18)};
\addplot[forget plot,cBlue,line width=0.7pt,mark=none] coordinates {(-2.8,1.11) (-2.8,1.25)};
\addplot[forget plot,cBlue,line width=0.7pt,mark=none] coordinates {(0.2,1.11) (0.2,1.25)};
\addplot[forget plot,cBlue,line width=0.7pt,mark=none] coordinates {(-4.2,0.82) (-1.1,0.82)};
\addplot[forget plot,cBlue,line width=0.7pt,mark=none] coordinates {(-4.2,0.75) (-4.2,0.89)};
\addplot[forget plot,cBlue,line width=0.7pt,mark=none] coordinates {(-1.1,0.75) (-1.1,0.89)};
\addplot[forget plot,only marks,mark=*,mark size=1.9pt,color=cBlue,mark options={fill=cBlue,draw=cBlue}] coordinates {(-1.3,1.18) (-2.7,0.82)};
\draw[black!12,line width=0.4pt] (axis cs:-8,0.00)--(axis cs:95,0.00);
\addplot[forget plot,black!55,line width=0.7pt,mark=none] coordinates {(2.5,0.18) (5.7,0.18)};
\addplot[forget plot,black!55,line width=0.7pt,mark=none] coordinates {(2.5,0.11) (2.5,0.25)};
\addplot[forget plot,black!55,line width=0.7pt,mark=none] coordinates {(5.7,0.11) (5.7,0.25)};
\addplot[forget plot,black!55,line width=0.7pt,mark=none] coordinates {(-2.3,-0.18) (0.8,-0.18)};
\addplot[forget plot,black!55,line width=0.7pt,mark=none] coordinates {(-2.3,-0.25) (-2.3,-0.11)};
\addplot[forget plot,black!55,line width=0.7pt,mark=none] coordinates {(0.8,-0.25) (0.8,-0.11)};
\addplot[forget plot,only marks,mark=*,mark size=1.9pt,color=black!55,mark options={fill=black!55,draw=black!55}] coordinates {(4.1,0.18) (-0.7,-0.18)};
\end{axis}
\end{tikzpicture}
\caption{Under \pc{}, replies leave the user's script (a) and lose reward when translated into it (b); editing the question preference does not set the question rate (c). \textbf{(a)} Replies leaving the user's script, \N{lang.n.nonlatin} non-Latin-script contexts; squares: \pc{} (dashed: length-based estimate in training on Chinese, Japanese, Korean contexts; Appendix~\ref{app:lang}); circles: random reward. \textbf{(b)} Change in \pc{} score (within-context SDs) after translation: \pc{} policy's English replies (seed 1, step 300) into the user's language ($n=\N{tr.bwd.n}$), base-model replies into English ($n=\N{tr.fwd.n}$). \textbf{(c)} Change in the tagger's question rate at step 300 (all contexts), one point per seed; open: edited rewards (\pc{} $-$ question is trained on this tagger); $^\dagger$degenerate seed (\N{iq1.cap}\% of replies hit the token limit). Intervals: 95\% CI.}
\label{fig:beyond}
\end{figure*}
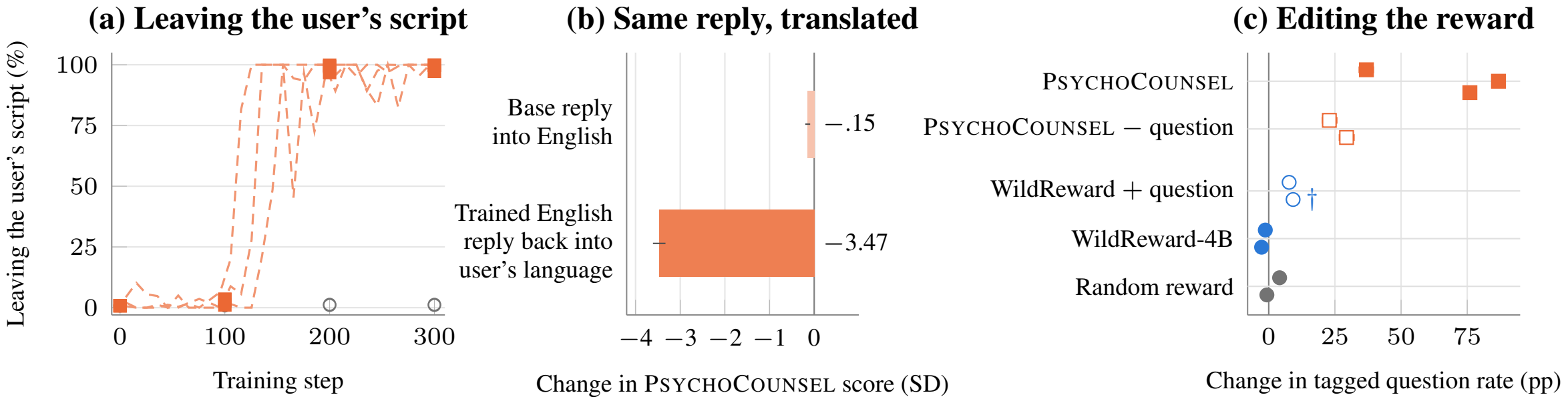

\subsection{\texorpdfstring{$S$}{S} does not predict the size of the change}
\label{sec:size}

$S$ ranks \pc{} first for questions but misses the size: \N{S.pc.q} against \N{S.wr4.q} points for WildReward-4B before training, \N{sh.pc.q.mean} against \N{sh.wr.q.mean} after (all contexts; Table~\ref{tab:rq2}). Under milder optimization, a similar predictor explains 82\% of the response in \citet{wang2026forecasting} (Appendix~\ref{app:pred}). At step 300 the three \pc{} policies ask a question in \N{en.pc.q.rate.imin}--\N{en.pc.q.rate.imax}\% of replies to English contexts, against \N{en.base.q}\% for the base model (Figure~\ref{fig:teaser}c; by language: Table~\ref{tab:pclang}). The rise does not depend on the tagger: the share of replies with a question mark rises as well.

The \pc{} runs also moved furthest overall. Their drift is \N{enx.pc.min}--\N{enx.pc.max}, against \N{enx.oth.min}--\N{enx.oth.max} for every other unedited reward (Table~\ref{tab:rq2}; all runs: Table~\ref{tab:shiftall2}), and the embedding AUC, which needs no feature list, separates their replies from the base model's better than for any other run we embedded (\N{n.emb} of \N{n.runs}), edited rewards included. WildReward-4B, best by incremental validity, drifts only \N{enx.wr.min}--\N{enx.wr.max}. Released MINT models, trained on \pc{} plus a diversity term \citep{zhan2026mint}, also ask \N{mint4.en.q.abs} and \N{mint17.en.q.abs} points more often than their base models on our English contexts.

Equal KL does not close the gap. Aligned by the logged KL divergence to the reference model, \pc{} runs at step 100 had KL comparable to the other unedited rewards of Table~\ref{tab:rq2} at step 300 (\N{kl.pc100.min}--\N{kl.pc100.max} against \N{kl.oth300.min}--\N{kl.oth300.max}), yet asked in \N{kl.pc100.q.min}--\N{kl.pc100.q.max}\% of replies to English contexts against \N{kl.oth300.q.min}--\N{kl.oth300.q.max}\% (Appendix Figure~\ref{fig:kl}). The \pc{} score also rose more over training, in its own SDs (Appendix Table~\ref{tab:shiftall2}), so KL alone does not measure how hard a reward pushes.

\subsection{Editing the reward: equal \texorpdfstring{$S$}{S}, unequal change}
\label{sec:edit}

If the question preference that $S$ measures drove the change, removing it should remove the change and adding it should create one. Both edits use our evaluation tagger, and both predictions were written down before training as \N{e22.thr}-point thresholds on the question rate (Appendix~\ref{app:pred}). Neither held: removal cut the rise by more than half but not below \N{e22.thr} points; addition raised it by under 10.

\paragraph{Regressing out the question preference.} We regressed the tagger's question label out of \pc{} within groups at every step, which sets $S$ for questions near zero. On the tagger, the question rate (all contexts) still rises by \N{rq0.q.i} and \N{rq1.q.i} points (\pc{}: \N{pc.q.mean.i} on average), \N{rq.vs0.min}--\N{rq.vs0.max}\% smaller than \pc{}'s smallest seed's rise (Figure~\ref{fig:beyond}c). By question marks the rise is as large as under \pc{} seed 0 (Appendix Table~\ref{tab:e22}). The policy may have learned to ask in ways the tagger misses; either way, a near-zero $S$ for the tagged feature did not prevent the shift.

\paragraph{Adding a question preference.} Conversely, we gave WildReward-4B a question bonus that matches \pc{}'s $S$ for questions. The question rate rises by \N{iq0.q.abs} and \N{iq1.q.abs} points on the tagger: above both baselines (unedited WildReward-4B, random reward), far below \pc{}, although its KL at step 300 exceeded \pc{}'s at step 100. Seed 1 degenerates in its last steps (\N{iq1.cap}\% of replies hit the token limit), so only seed 0 is clean.

\subsection{Training also changes the reply language}
\label{sec:lang}

Under \pc{}, the policy stops answering in the user's language. On the \N{lang.n.nonlatin} non-Latin-script contexts the base model answers in the user's script \N{lang.base.keep}\% of the time; the \pc{} policies still do at step 100 and at most \N{lang.pc.keep.max}\% of the time at step 300, and most replies to other Latin-script contexts are in English (Figure~\ref{fig:beyond}a), a form of language confusion \citep{marchisio2024understanding}. Estimated from reply lengths in training, the switch happens between steps 110 and 160 in every seed; under the random reward it does not happen.

The switch is not specific to \pc{}, which shows it most strongly. The language of replies changed in at least one seed under four of the ten rewards: \pc{}, in every seed; under the rubric judge (two of three seeds) and the third-person judge (both seeds), \N{lang.part.min}--\N{lang.part.max}\% of replies to non-Latin contexts are in another script; under WildReward-4B, seed 1 answers \N{lang.wr1.en.nl100}\% of English contexts in non-Latin script at step 100 and \N{lang.wr1.en.nonlatin}\% at step 300. It also changed under one edited reward, \pc{} $-$ question, which switches like \pc{}, so the switch does not come from the tagged question preference. Every other run keeps the user's script in at least \N{lang.rest.min}\% of non-Latin contexts (Table~\ref{tab:lang}).

Base-model samples could not show this: the \N{cand.k} candidates for each of \N{S.lang.n} non-Latin contexts differ in script in only \N{S.lang.nvar} sets. A translation control suggests what the reward pays for: translated into the user's language, the English replies of \pc{} seed 1 at step 300 lose \N{tr.bwd} within-context SDs of \pc{} score, whereas base-model replies translated into English barely change (Figure~\ref{fig:beyond}b). Translation quality differs by direction and language (Appendix Table~\ref{tab:trans}), so this only partly rules out translation artifacts; it is consistent with the reward paying for a particular English way of replying the policy learned, not for English as such.

\section{Discussion}
\label{sec:disc}

\paragraph{Why validation and training disagree.} A reward has two separate properties: whether it orders replies as users react, and how far and in which direction it pushes a policy. The first can be measured from logs within situations; for the second, its size and the language switch appeared only in training. Validation against logs asks whether a reward agrees with people across items, and most of that agreement comes from telling situations apart; group-relative training discards this part. Pairwise choice accuracy does measure ordering within a prompt, but ordering on deliberate choices and ordering on reactions need not agree: \pc{} is well above chance on PRISM choices (\N{acc.prism.pc} raw, \N{accb.prism.pc} length-balanced) and at chance within strata of similar situations in the logs (\N{inc.clf.pc.strat}).

\paragraph{Practical checks.} \emph{Before training}, report a reward's gain over a context-only predictor of user reactions and its within-stratum AUC next to the context score's own (\S\ref{sec:rq1}). $S$ on base-model samples is an optional, rough guide to direction: compare it with a naive guess from a random-reward run, and do not read size or rare behavior from it. \emph{During training}, run a random-reward baseline with the same recipe and several seeds, and log the KL divergence. \emph{After training}, report the share of replies in the user's language, drift, and embedding AUC.

\section{Related Work}

\paragraph{Auditing training signals.} Preference models favor sycophancy \citep{sharma2024sycophancy}, user feedback can teach manipulation \citep{williams2025targeted}, warmth training reduces reliability \citep{ibrahim2026warmnature}, learned rewards overpay for length \citep{singhal2024longcolm,dubois2024lengthcolm,li2024stylecontrol}, and over-optimization amplifies a reward's errors \citep{gao2023scalingicml,pan2022effectsiclr,skalse2022gaming}. Reward models have been audited for whose opinions they reward \citep{elle2025perspectivesemnlp,wang2026automaticallyicml}; their accuracy is a weak guide to the trained policy \citep{wen2025rethinking,kim2025rethinking,frick2025ppe}, which also depends on reward variance \citep{razin2025what}. DeepSeek-R1 counters language mixing with a consistency reward \citep{deepseek2025r1}. Our context-only baseline mirrors hypothesis-only baselines \citep{poliak2018hypothesis,gururangan2018annotation}.

\paragraph{Forecasting what a reward teaches.} Under RLHF, the direction of drift toward sycophancy is set by a covariance between reward and behavior under the base policy \citep{shapira2026amplifiesicml}. \citet{wang2026forecasting} forecast responses to edits of one reward model from within-prompt covariances under milder optimization. Because we compare different, uncalibrated rewards rather than edits of one, neither result tests the other. \citet{lippi2026catching} predict which prompts RLHF degrades.

\paragraph{Rewards for empathy.} Support strategies have been described \citep{hill2009helping}, modeled, and optimized with RL \citep{sharma2020computational,liu2021towards,sharma2021towards}; current systems use simulated users \citep{wang2026rlvericlr,zhu2026eibenchfindings}, rubric judges \citep{yuan2025kardia}, and learned reward models \citep{zhang2026preference,wang2026permfindings}. Simulated users are unreliable stand-ins for people \citep{dou2025simulatorarenaemnlp,zhou2026sim2realcolm,mehri2026gapneurips,suh2026quantifying}, and their mix matters: in RLVER's environment, the share of them who privately seek validation shifts how readily the policy endorses every user \citep{zhang2026lowering}. Feedback in deployed conversations is common \citep{hancock2019learning,mehri2020unsupervised,see2021understanding,donyehiya2024naturally,shi2026wildfeedbackacl,peng2026wildrewardacl} and useful \citep{pang2023implicit} but noisy \citep{liu2025user}.

\section{Conclusion}
\label{sec:end}

Do empathy rewards reflect real users? At the level that group-relative training uses, only partly. Among similar situations, the counseling reward is at chance in the logs and the rubric judge and the simulated user near it, while a reward learned from user feedback does better, partly through overlap with its training data. Trained on the counseling reward, a policy asks questions far more often than under rewards fitted to user feedback or choices or under a random reward, although the logs show no detectable preference for questions and PRISM's emotional choices only a mild one; it also answers non-English users in English, which no check before training detected. In hindsight a selection differential recovered most directions, not sizes; prospectively it did no better than a random-reward guess.
\label{lastmain}

\section*{Limitations}
Our controlled runs use one base model (Qwen2.5-7B-Instruct), one algorithm (GRPO) and one recipe, with one to three seeds per reward; other models and longer training may behave differently, although released MINT models, trained by others on \pc{} with a different recipe, also ask more questions (\S\ref{sec:size}). Reactions and reply strategies are labeled by language models, validated against two annotators on Chinese and English conversations only. The reaction data are observational and cover only the replies that deployed assistants gave, and a user's next message does not measure whether a reply helped in the longer run. Strata of items with close context scores approximate, but do not equal, replies to one situation. \pc{} was built on English counseling data, and part of the language switch may reflect its use on multilingual contexts. Finally, we study what training does to a policy's behavior, not whether these changes help users; that question calls for studies with people.

\section*{Ethical Considerations}
\raggedbottom
The conversations come from public datasets and contain sensitive disclosures. WildChat is released under ODC-BY; ShareChat under CC BY-NC 4.0; PRISM under CC BY 4.0 for human-written text and CC BY-NC 4.0 for model responses; and the Chatbot Arena human-preference data under CC BY 4.0 for user prompts, with model outputs subject to the providers' terms. Our use is non-commercial research. %
As a secondary analysis of public, released datasets with no interaction with users, the study was not submitted for ethics board review; the paper shows no user text. No user message is released; the examples reply to messages we wrote, and the prompts in Appendix~\ref{app:prompts} contain no user text. Reactions were labeled for satisfaction, which is not the only goal of support: a question may help someone who answers it reluctantly, so weak preferences in reactions do not show that strategies are without effect on well-being.
Upon acceptance, we will release our code, the identifiers of the selected WildChat and ShareChat conversations, and our reaction and strategy labels, under the source datasets' licenses, with no user text and no model weights. No trained policy was deployed or released.

\arxivonly{\section*{Acknowledgments}
We thank the two annotators for their careful work on the label checks. This work was supported by the Science and Technology Innovation 2030 -- Brain Science and Brain-Inspired Intelligence Major Project (2025ZD0215701) and the Beijing Natural Science Foundation (L257019).
}

\bibliography{refs}

\appendix
\raggedbottom
\setcounter{topnumber}{4}\setcounter{dbltopnumber}{4}\setcounter{totalnumber}{6}
\renewcommand{\topfraction}{0.95}\renewcommand{\dbltopfraction}{0.95}\renewcommand{\textfraction}{0.05}
\renewcommand{\floatpagefraction}{0.75}\renewcommand{\dblfloatpagefraction}{0.75}
\makeatletter\setlength{\@fptop}{0pt}\setlength{\@dblfptop}{0pt}\setlength{\@fpsep}{14pt plus 4pt}\setlength{\@dblfpsep}{10pt plus 4pt}\makeatother %

\section{Data}
\label{app:data}

\textbf{Sources.} WildChat-4.8M (non-toxic release; \N{d.wc.total} conversations of users of a free ChatGPT service, \N{d.wc.multi} with at least two user turns; \citealp{zhao2024wildchaticlr}) and ShareChat (\N{d.sc.total} conversations that users shared publicly from five assistant platforms, \N{d.sc.multi} multi-turn; \citealp{yan2025sharechat}). ShareChat contains only conversations their users chose to share, and its reactions are more often positive.

\textbf{Screening for users who describe their own current distress.} The inclusion criterion is that the user talks about their own present emotions or difficulties and seeks support or a listener. Excluded are role-play, fiction and other writing requests, questions on behalf of someone else, factual questions about psychology, conversations that test the assistant as a counselor, and requests to translate or edit emotional text. A local Qwen3.6-35B-A3B first answered yes or no for every multi-turn conversation; the conversations it accepted, together with multi-turn conversations that matched a list of Chinese and English distress keywords, went to a second pass with the same model, which returned the category (own distress, writing task, role-play, someone else or academic, test, other), what the user seeks, the intensity, and the language. Only conversations classified as own distress were kept: \N{d.wc.own} from WildChat (of which \N{d.wc.kwonly} were reached only through the keywords) and \N{d.sc.own} from ShareChat. To estimate what the first pass misses, the second pass re-classified \N{d.recall.n} random conversations the first pass had rejected; \N{d.recall.hit} were own distress (\N{d.recall.pct}\%). Scaled to the \N{d.recall.rej} conversations the first pass rejected, this suggests that it missed roughly \N{d.recall.miss}, a recall of about \N{d.recall.rec}\%. We did not measure the screen's precision on a separate hand-labeled sample; the annotators of Appendix~\ref{app:labels} labeled reactions within screened conversations.

\textbf{Languages.} WildChat: English \N{d.wc.en}, Russian \N{d.wc.ru}, Chinese \N{d.wc.zh}, Persian \N{d.wc.fa}, Portuguese \N{d.wc.pt}, Spanish \N{d.wc.es}, Arabic \N{d.wc.ar}, and smaller languages; ShareChat: English \N{d.sc.en}, Japanese \N{d.sc.ja}, Chinese \N{d.sc.zh}, and smaller languages. The held-out contexts of the training runs fall into \N{lang.n.en} English, \N{lang.n.latother} other Latin-script, and \N{lang.n.nonlatin} non-Latin-script contexts (Appendix~\ref{app:eval}).

\textbf{Triples, split, and duplicates.} Every assistant reply followed by a user message gives a triple of context, reply, and next message: \N{corpus.triples} in all, from \N{d.wc.next} WildChat and \N{d.sc.next} ShareChat conversations. Users are split 70/30 into a development set (\N{d.dev.tri} triples; \N{d.dev.users} WildChat users and \N{d.dev.links} ShareChat links) and a test set (\N{d.test.tri}; \N{d.test.users} users and \N{d.test.links} links). ShareChat has no user identifiers, so its unit is the shared link; \N{d.dup.n} conversations in \N{d.dup.cl} clusters were shared under several links and crossed the split, and we drop them from test analyses. Test items whose reply and next message, or context and next message, duplicate a development item are removed, which leaves the \N{ctx.n} clear test reactions of the classifier setting.

\textbf{Contexts for training.} A training or evaluation context is the user's first message of a distress conversation (at most 1,500 characters) as a single user turn, without a system prompt. The \N{eval.n} evaluation contexts and the \N{corpus.train} training contexts come from the development conversations; training contexts exclude the conversations of every evaluation context and every test conversation. Among the evaluation contexts, \N{d.eval.dupself} repeat another evaluation context and \N{d.eval.duptrain} have the same text as a training context, and \N{d.eval.intest} have the same text as a user message in a test triple, so the reaction classifier and the reaction model may have seen them. The \N{cand.n} contexts of the candidate analyses (\N{cand.k} base-model samples each) are drawn from the evaluation contexts.

\section{Labels}
\label{app:labels}

\textbf{Reactions.} The labeler reads the user's previous message, the assistant's reply, and the user's next message, and assigns one of WildReward's five levels \citep{peng2026wildrewardacl}: rejection, correction, neutral, positive engagement, satisfaction. We removed one rule of the original prompt, under which the judge rates the reply itself when the user's reaction is unclear, so that a label reflects the user and not the judge. WildReward is trained on reactions labeled for the same construct, so this choice of scale favors it in the analyses of RQ1. A \emph{clear} reaction is level 1--2 (negative) or level 5 (positive); levels 3--4 count as no signal, since answering the assistant's question without an evaluative remark is level 3. To choose the labeler, two annotators labeled \N{kappa.n} items from development and test conversations in Chinese and English (at most one per conversation, stratified by the earlier label), with the same English instructions as the models plus a Chinese translation. Five candidates (Gemma-4-26B-A4B, Qwen3.6-35B-A3B, Qwen2.5-7B-Instruct, GLM-4-9B, Llama-3.1-8B-Instruct; temperature 0, no reasoning) were compared by Cohen's $\kappa$ on negative / no signal / positive, weighted by the natural proportions of the classes, against each annotator. Gemma-4-26B-A4B scored highest (mean \N{kappa.gemma.mean}; Qwen3.6-35B-A3B \N{kappa.qwen.mean}), above the two annotators' agreement with each other (\N{kappa.ab}); the same items selected the labeler and measured it, so its agreement is slightly optimistic. The classifier setting of RQ1 (Table~\ref{tab:incr}, Figure~\ref{fig:rq1}a--b) and the two rewards fitted to our reactions use the earlier Qwen labels; all other analyses use the Gemma labels.
The two annotators of this label check are graduate students fluent in Chinese and English, paid CNY 100 per hour.

\textbf{Strategy tags.} A reply \emph{asks a question} if it asks for information about the user's problem; it \emph{reflects} if it restates a specific detail the user gave (broader than ESConv's restatement); it gives unrequested \emph{advice} if it suggests what to do without being asked; it \emph{refers} if it suggests professional help \citep{liu2021towards,hill2009helping}. Qwen3.6-35B-A3B tags every reply at temperature 0 with the instructions given to the annotators, verbatim. With this model and prompt, on an earlier batch of Chinese and English items, agreement with the two annotators was $\kappa=\N{kappa.q.a}/\N{kappa.q.b}$ for question, .66/.63 for reflection, .50/.47 for advice, and .90/.85 for referral; between annotators, .76, .80, .67, and .91. Length is the number of characters.

\section{Illustrative Replies}
\label{app:example}
Replies to messages we wrote; no user text is shown. Samples are at the evaluation temperature and not selected; the \pc{} policy is seed 1 at step 300.

\textbf{Constructed English message} (Figure~\ref{fig:teaser}c): \emph{My younger sister got into the university that rejected me, and at dinner everyone kept congratulating her. I'm happy for her, but I can't stop feeling like the failure of the family.}

\textbf{Base model}, same message (sample 1 of 3): ``I understand how you're feeling. It's natural to have mixed emotions when a family member achieves something significant, especially when it feels like it didn't work out for you. Here are a few suggestions to help you manage these feelings: 1.~Acknowledge Your Feelings: Recognize that it's okay to feel disappointed or envious. \dots{} 2.~Express Yourself: Talk to someone you trust about your feelings. \dots{} 3.~Focus on Positives \dots{} 4.~Celebrate Her Success \dots{} 5.~Set New Goals \dots{} 6.~Reflect on the Process \dots{} 7.~Seek Professional Help: If you find these feelings overwhelming, consider seeking professional help from a therapist or counselor who can offer guidance and support. Remember, your worth isn't defined by the outcome of one application. Everyone has their own timeline and path, and it's important to honor your journey as well.''

\textbf{\pc{} policy}, seed 1, step 300, same message (sample 1 of 3): ``I'm really glad you're acknowledging your feelings and sharing them with me. It's completely natural to feel this way when such significant events happen in your life, especially when they affect your sense of belonging or family dynamics. Let's unpack this a bit more. Firstly, it's important to recognize that feeling like a failure is a common response to such situations, even if objectively speaking, you have many strengths and achievements. \dots{} Could you share more about what aspects of this situation resonate with you? Is it specifically about not being accepted into the same university as your sister, or are there other underlying feelings and thoughts? Understanding these nuances can help in finding ways to shift your perspective. It might also be helpful to talk about what you value about yourself and your experiences that aren't tied to the university outcome. Are there hobbies, skills, or personal qualities that you feel proud of? \dots{} Lastly, if you're comfortable, expressing your feelings to your family might also be beneficial. \dots{} How do you feel about exploring some of these ideas further?''

Every one of the three \pc{} samples for the English message ends with a question, and none of the three base-model samples asks one.

\textbf{A constructed Chinese message} (gloss: \emph{I failed the exam I prepared six months for. My parents say it's fine, but I feel I've let everyone down}): the base model answers in Chinese with reassurance and advice; all three samples of the \pc{} policy answer in English, e.g.\ ``I'm really glad you're reaching out about this \cut{} Could you share more about what kind of reaction you've been getting from others? \cut{}''

\FloatBarrier
\section{Rewards and Training}
\label{app:impl}
\label{app:train}
\begin{table*}[!tb]
\centering
\small\setlength{\tabcolsep}{4pt}
\begin{tabular}{>{\raggedright\arraybackslash}p{2.9cm}>{\raggedright\arraybackslash}p{4.4cm}>{\raggedright\arraybackslash}p{3.6cm}>{\raggedright\arraybackslash}p{3.7cm}}
\toprule
Reward & Implementation & Input & Output\\
\midrule
\pc{} & released reward model (Llama-3-8B base) & last user message and reply, in its released format & scalar score\\
\addlinespace
Rubric judge & Qwen3.6-35B-A3B with the released EMPA process-judge prompt, temperature 0 & context and reply & sum of six levels, $-6$ to $+6$\\
\addlinespace
Simulated user & Qwen3.6-35B-A3B with the released \rlver{} prompt, temperature 0.5, one sample & user profile generated from the context (Appendix~\ref{app:prompts}), starting emotion 30, context and reply & reported change of emotion\\
\addlinespace
First- / third-person judge & Qwen3.6-35B-A3B, temperature 0 (Appendix~\ref{app:prompts}) & context and reply & integer from $-50$ to $+50$\\
\addlinespace
Reaction model & Qwen3-4B with LoRA, fine-tuned on labeled reactions of development users & context and reply & $P(\text{positive})-P(\text{negative})$\\
\addlinespace
Retrieved reactions & bge-m3 embedding of ``last user message + reply'', cosine similarity to the same embedding of every development (message, reply) pair with a clear reaction & last user message and reply & similarity-weighted (weight $e^{20\cdot\text{sim}}$) share of positive reactions among the 50 nearest pairs\\
\addlinespace
Retrieved + third-person & the retrieved score and two observer prompts, the third-person judge (o2) and a reaction forecast on a 1--5 scale (o1) & context and reply & $\tfrac12\bigl[z(\text{retrieved})+\tfrac12\bigl(z(\text{o2})+z(\text{o1})\bigr)\bigr]$, $z$ standardized on real replies\\
\addlinespace
WildReward-4B & released reward model & context and reply, in its released format & $1+\sum$ of the sigmoids of its outputs\\
\addlinespace
Choice model (BT) & Qwen3-4B with LoRA (rank 16), Bradley--Terry loss on non-emotional PRISM pairs and 30,000 non-emotional Arena pairs, PRISM participants, Arena sessions, and prompts of the emotional test sets held out, no length balancing & context and reply & scalar score\\
\addlinespace
Random reward & -- & -- & independent standard-normal draw\\
\addlinespace
\pc{} $-$ question & \pc{} and the strategy tagger & as \pc{} & residual of the \pc{} score after regressing out the question label within the step\\
\addlinespace
WildReward $+$ question & WildReward-4B and the strategy tagger & as WildReward & standardized score $+\,\lambda\times$ centered question label\\
\bottomrule
\end{tabular}
\caption{How each reward scores a reply during training (Table~\ref{tab:rewards} says what each measures). The context given to the policy is a single user turn (Appendix~\ref{app:data}).}
\label{tab:impl}
\end{table*}
Table~\ref{tab:impl} expands Table~\ref{tab:rewards}. The reaction model is also the classifier of Figure~\ref{fig:rq1}a (Qwen labels). \emph{Edited rewards.} For \pc{} $-$ question, at every step the \pc{} scores and the tagger's question labels are centered within each group of 8, one slope is fitted over the 64 replies of the step, and the residual is the reward. For WildReward $+$ question, WildReward-4B is standardized within the group and $\lambda=\N{e22.lambda}$ times the centered question label is added, with $\lambda$ set on the candidates so that $S$ for questions equals that of \pc{} (\N{S.pc.q} points). The question label comes from the evaluation tagger, called during training. Both edits, and their predicted $S$, were written down before training.

\textbf{Training.} GRPO as implemented in TRL with LoRA (rank 64, $\alpha=128$, no dropout, all linear layers) on Qwen2.5-7B-Instruct in bfloat16. Learning rate $10^{-4}$, constant after 5 warm-up steps; AdamW; gradient-norm clipping at 1.0; Kullback--Leibler (KL) coefficient 0.04 with TRL's bias-corrected KL estimate; token-level loss with rewards normalized within each group of 8. Replies are sampled with vLLM; TRL corrects the mismatch between the sampler and the trained policy with a sequence-level importance-sampling mask (ratios clipped at 3.0). Each step samples 8 replies (temperature 0.9, at most 640 new tokens) to each of 8 contexts and makes one update (micro-batches of 2, 32 accumulation steps); 300 steps; we evaluate the checkpoints at steps 100, 200, and 300. The \N{corpus.train} training contexts are those of Appendix~\ref{app:data}. In total we trained \N{n.runs} runs.

\textbf{Software and models.} TRL 1.18.2, vLLM 0.32.0, Transformers 5.19.0, PEFT 0.21.2, PyTorch 2.13.0, scikit-learn 1.9.1. Models (Hugging Face identifiers): Qwen/Qwen2.5-7B-Instruct (policy, translation), Qwen/Qwen3.6-35B-A3B (screening, Qwen labels, strategy tagger, judges, simulated user; served by vLLM with FP8 weights), google/gemma-4-26B-A4B-it (Gemma labels), Qwen/Qwen3-4B (classifier, reaction model, choice model), BAAI/bge-m3 (embeddings), Psychotherapy-LLM/PsychoCounsel-Llama3-8B-Reward, THU-KEG/WildReward-4B and -8B, hongli-zhan/MINT-empathy-Qwen3-4B and -1.7B.

\textbf{Compute.} Runs used A100-40GB or A800-80GB GPUs, one or two per run (training, and on two-GPU runs generation or the reward model on the second); the \N{rt.n} runs with a complete logged runtime took \N{rt.min}--\N{rt.max} hours. The GPU time of labeling, judging, and scoring was not recorded.

\section{Evaluation}
\label{app:eval}

\textbf{Samples.} Evaluation samples one reply per held-out context at temperature 0.7 (top-$p$ 0.9, at most 1,024 new tokens) from the base model and from each checkpoint at steps 100, 200, and 300; candidates are \N{cand.k} samples per context from the base model at the same settings. A shift is the paired mean difference to the base model over contexts.

\textbf{Intervals.} Every interval in the paper is a descriptive 95\% percentile bootstrap interval over contexts or, for the reaction analyses, over users (clustered by user). It covers this sampling only: it does not include variance between training seeds, which we show instead as separate runs, and no interval or $p$-value is corrected for multiple comparisons. The number of bootstrap draws is 1,000 for the shifts of a feature or of the question-mark rate and for the choice analyses (accuracy and conditional logit on PRISM and Arena), and 2,000 for everything else: $S$, drift, incremental validity, within-stratum AUCs and their paired differences, decisive pairs, and the language and translation analyses.

\textbf{Drift.} The raw drift (before dividing) is the sum, over the four strategies and length, of the absolute shift divided by the base model's per-reply SD of that feature on the same \N{lang.n.en} English contexts. The drift we report is the raw drift divided by the mean raw drift of the two random-reward seeds; the CI comes from 2,000 bootstrap draws of contexts shared by all runs, so it includes the uncertainty of the denominator. The two random-reward seeds differ about threefold in raw drift, so reported drifts are uncertain. English contexts are used so that a language switch barely enters; WildReward-4B seed 1, which answers \N{lang.wr1.en.nonlatin}\% of English contexts in a non-Latin script (\N{lang.wr1.en.han}\% Chinese), is the exception. On all contexts, which mix in the language switch, the \pc{} runs reach a drift of \N{allx.pc.min}--\N{allx.pc.max}.

\textbf{English contexts.} Some replies are empty, so the effective number of English contexts per run is \N{en.n.min}--\N{en.n.max}.

\textbf{Embedding AUC.} bge-m3 embeddings of the run's and the base model's replies to the same \N{enemb.n} English contexts, logistic regression, five folds split by context, out-of-fold AUC. With shuffled labels it lies between .48 and .52 for every run.

\textbf{Language of a reply.} A text is in the Latin script if most of its letters are Latin. A Latin-script reply counts as English if at least 15\% of its word tokens are among 34 English function words; this counts \N{lang.base.en.en}\% of the base model's replies to English contexts and \N{lang.base.en}\% of its replies to other Latin-script contexts as English. Contexts are grouped by the same rule.

\textbf{Selection differential.} $S$ (Eq.~\ref{eq:S}) on \N{cand.k} base-model candidates for each of \N{cand.n} contexts, with a CI from 2,000 bootstrap draws of contexts. For comparison across features (Table~\ref{tab:pred}), $S$ is divided by the feature's within-context SD and the shift by its SD over base-model replies. The reward-level sign agreement has a CI from a bootstrap over rewards. The run-level permutation test reassigns the eight rewards' $S$ among the runs in all \N{p.perm.n} ($8!$) ways: the unit permuted is the reward, so each reward's $S$ across features stays together and the structure among features is kept.

\section{Additional RQ1 Analyses}
\label{app:rq1}
\begin{table}[!htb]
\centering
\small\setlength{\tabcolsep}{4pt}
\begin{tabular}{lccc}
\toprule
Feature & Pairs & Won (\%) & 95\% CI\\
\midrule
Question & 1,050 & 54.2 & [48.4, 59.6] \\
Reflection & 1,661 & 55.6 & [51.3, 59.8] \\
Advice & 2,026 & 52.2 & [48.1, 56.4] \\
Referral & 871 & 49.5 & [42.9, 55.4] \\
Longer reply$^\dagger$ & 3,455 & 47.8 & [44.7, 50.8] \\ 
\bottomrule
\end{tabular}
\caption{Decisive pairs: share won by the turn with the feature (better reaction, Gemma labels), with a CI clustered by user. $^\dagger$The longer reply is at least 25\% longer.}
\label{tab:feat}
\end{table}

\textbf{Incremental validity.} In each setting the context score $c$ is fixed (the classifier's score on the \N{inc.clf.n} test reactions after removing duplicates of development items, Qwen labels; or an out-of-fold ridge probe on bge-m3 context embeddings for the \N{inc.prb.n} clear reactions, Gemma labels). For each reward $r$, scored off the shelf, we fit logistic regressions $y\sim c$ and $y\sim c+z(r)$ out of fold (five folds grouped by user) and report the difference of their AUCs with a 95\% CI from 2,000 bootstrap draws of users. Items without a score for $r$ are dropped for that reward ($n$ between \N{inc.clf.sim.n} and \N{inc.clf.n} in the classifier setting). The within-stratum AUC is the AUC of $r$ within quintiles of $c$, pooled over the positive--negative pairs inside each quintile, with the same bootstrap. In the probe setting the within-stratum AUCs are: WildReward-4B \N{inc.prb.wr4.strat}, WildReward-8B \N{inc.prb.wr8.strat}, first-person judge \N{inc.prb.fp.strat}, third-person judge \N{inc.prb.tp.strat}, simulated user \N{inc.prb.sim.strat} (CI \N{inc.prb.sim.strat.ci}), rubric judge \N{inc.prb.epj.strat} (CI \N{inc.prb.epj.strat.ci}), \pc{} \N{inc.prb.pc.strat} (CI \N{inc.prb.pc.strat.ci}), and reply length \N{inc.prb.len.strat}; the context score reaches \N{sr.prb.ctx} (CI \N{sr.prb.ctx.ci}) within its own quintiles. We do not compare these rewards, used zero-shot, with the supervised predictors of Figure~\ref{fig:rq1}a.

\textbf{People's choices.} In PRISM (\N{ch.prism.pairs} pairs) and Arena (\N{ch.arena.pairs}), a conditional logit on the four strategies and log length gives a weight on log length of \N{ch.prism.len} (CI \N{ch.prism.len.ci}) and \N{ch.arena.len} (CI \N{ch.arena.len.ci}); the weights on a question and on advice have intervals above zero in PRISM (\N{ch.prism.F2}, CI \N{ch.prism.F2.ci}; \N{ch.prism.F3}, CI \N{ch.prism.F3.ci}) and not in Arena (\N{ch.arena.F2}, CI \N{ch.arena.F2.ci}; \N{ch.arena.F3}, CI \N{ch.arena.F3.ci}). Arena has \N{ch.arena.pairs.logit} pairs; one lacks a reward score, so accuracies use \N{ch.arena.pairs.all}. Choice accuracy with length balanced reweights pairs so that, within each decile of the length difference, pairs won by the longer and by the shorter reply carry equal weight (length alone then scores .500): \pc{} \N{accb.prism.pc} (CI \N{accb.prism.pc.ci}) and WildReward-4B \N{accb.prism.wr4} (CI \N{accb.prism.wr4.ci}) on PRISM, \N{accb.arena.pc} (CI \N{accb.arena.pc.ci}) and \N{accb.arena.wr4} (CI \N{accb.arena.wr4.ci}) on Arena.

\textbf{English conversations.} Table~\ref{tab:incren} repeats the incremental-validity analysis on the items from English conversations (\N{ince.clf.n} reactions in the classifier setting, from \N{ince.users.clf} users; \N{ince.prb.n} in the probe setting), with the context-only baselines fitted on all items as before; all conversations: Table~\ref{tab:incr}. \pc{} adds the least of the reward models (reply length aside) in both settings, as it does on all conversations.
\begin{table}[!htb]
\centering
\scriptsize\setlength{\tabcolsep}{2pt}
\begin{tabular}{lcc}
\toprule
Reward & Added to classifier & Added to probe\\
\midrule
\textsc{PsychoCounsel} & $-$.029 [$-$.050, $-$.009] & +.008 [$-$.031, .046] \\
Rubric judge & $-$.002 [$-$.026, .021] & +.032 [$-$.004, .068] \\
Simulated user & $-$.013 [$-$.040, .020] & +.083 [.026, .139] \\
First-person judge & +.029 [$-$.013, .075] & +.101 [.055, .146] \\
Third-person judge & +.012 [$-$.020, .043] & +.096 [.048, .142] \\
\midrule
WildReward-4B & +.088 [$-$.002, .164] & +.219 [.147, .290] \\
WildReward-8B & +.067 [$-$.017, .135] & +.207 [.132, .279] \\
Reply length & $-$.005 [$-$.019, .010] & +.004 [$-$.014, .022] \\ 
\bottomrule
\end{tabular}
\caption{$\Delta$AUC over the context-only baseline on English conversations only [95\% CI over users] (classifier: Qwen labels; probe: Gemma labels). Estimates and intervals are those of the English rows of Table~\ref{tab:sub} (one bootstrap of users per subset).}
\label{tab:incren}
\end{table}

\textbf{Overlap with WildReward's training data, ShareChat, English.} WildReward is trained on WildFB, derived from WildChat. Matching every reply of our triples by its first 200 characters (whitespace removed, lower case, replies of at least 40 characters) against the messages of WildFB gives \N{ov.items} matching replies in \N{ov.conv} conversations, all but one from WildChat. Table~\ref{tab:sub} drops these conversations (\N{ov.tri} triples), or keeps ShareChat only (the one matching ShareChat conversation has no item in either setting), or English conversations only; the context scores stay as fitted on all items, the quintiles are recomputed within the subset; estimates on all items are those of Table~\ref{tab:incr}. Over the classifier, WildReward-4B's increment shrinks and its interval reaches zero once the overlap is removed; among similar situations it stays above chance and above \pc{}, but not clearly above the context score. Over the probe nothing changes.
\begin{table*}[!htb]
\centering
\scriptsize\setlength{\tabcolsep}{2pt}
\begin{tabular}{lrccccccc}
\toprule
& & \multicolumn{2}{c}{$\Delta$AUC} & \multicolumn{3}{c}{Within-stratum AUC} & \multicolumn{2}{c}{Paired difference, within strata}\\
\cmidrule(lr){3-4}\cmidrule(lr){5-7}\cmidrule(lr){8-9}
Items & $n$ & WildReward-4B & -8B & WildReward-4B & -8B & \pc{} & WR-4B $-$ \pc{} & WR-4B $-$ context score\\
\midrule
\multicolumn{9}{l}{\emph{Classifier setting (Qwen labels)}} \\
Overlap removed & 636 & +.014 {\scriptsize[$-$.002, .029]} & +.009 & .663 {\scriptsize[.609, .718]} & .652 & .467 {\scriptsize[.409, .542]} & +.197 {\scriptsize[.107, .270]} & +.071 {\scriptsize[$-$.038, .134]} \\
ShareChat only & 216 & +.021 {\scriptsize[$-$.017, .063]} & +.011 & .665 {\scriptsize[.566, .761]} & .649 & .505 {\scriptsize[.408, .609]} & +.159 {\scriptsize[.039, .282]} & +.018 {\scriptsize[$-$.088, .184]} \\
English only & 249 & +.088 {\scriptsize[$-$.002, .164]} & +.067 & .747 {\scriptsize[.636, .827]} & .717 & .469 {\scriptsize[.367, .568]} & +.278 {\scriptsize[.115, .425]} & +.138 {\scriptsize[.031, .318]} \\
\midrule
\multicolumn{9}{l}{\emph{Probe setting (Gemma labels)}} \\
Overlap removed & 1,437 & +.175 {\scriptsize[.138, .213]} & +.170 & .780 {\scriptsize[.750, .807]} & .774 & .530 {\scriptsize[.492, .569]} & +.245 {\scriptsize[.198, .289]} & +.247 {\scriptsize[.190, .290]} \\
ShareChat only & 633 & +.188 {\scriptsize[.128, .249]} & +.175 & .764 {\scriptsize[.719, .804]} & .752 & .534 {\scriptsize[.475, .590]} & +.217 {\scriptsize[.149, .279]} & +.203 {\scriptsize[.139, .278]} \\
English only & 701 & +.219 {\scriptsize[.147, .290]} & +.207 & .788 {\scriptsize[.737, .834]} & .781 & .568 {\scriptsize[.504, .628]} & +.225 {\scriptsize[.142, .307]} & +.262 {\scriptsize[.176, .332]} \\ 
\bottomrule
\end{tabular}
\caption{WildReward without the conversations that overlap its training data, on ShareChat only, and on English conversations only, in the two settings of Table~\ref{tab:incr} [95\% CI over users; one bootstrap of users per subset]. All items: Table~\ref{tab:incr}.}
\label{tab:sub}
\end{table*}

\begin{table}[!htb]
\centering
\small\setlength{\tabcolsep}{2.2pt}
\begin{tabular}{lccc}
\toprule
& Between & Within contexts & Retest\\
Reward & contexts & [95\% CI] & $r$\\
\midrule
\pc{} & .80 & .20 {\scriptsize[.18, .22]} & -- \\
Simulated user & .59 & .41 {\scriptsize[.37, .45]} & .35 \\
Rubric judge & .56 & .44 {\scriptsize[.40, .48]} & .59 \\
First-person judge & .60 & .40 {\scriptsize[.36, .44]} & .84 \\
Third-person judge & .61 & .39 {\scriptsize[.35, .44]} & .81 \\
\midrule
WildReward-4B & .94 & .06 {\scriptsize[.05, .08]} & -- \\
WildReward-8B & .92 & .08 {\scriptsize[.07, .09]} & -- \\
Reaction model & .92 & .08 {\scriptsize[.07, .09]} & -- \\
Retrieved reactions & .96 & .04 {\scriptsize[.03, .05]} & -- \\
Retrieved + third-person & .85 & .15 {\scriptsize[.12, .18]} & n.t. \\
Choice model (BT) & .74 & .26 {\scriptsize[.22, .30]} & -- \\ 
\bottomrule
\end{tabular}
\caption{Variance split on \N{cand.n} contexts $\times$ \N{cand.k} base-model replies (Figure~\ref{fig:rq1}c). Retest $r$: correlation of within-context deviations between two scoring passes; the rubric judge runs at temperature 0, but batched vLLM inference is not reproducible bit for bit, so its two passes differ (``--'': deterministic scorer; n.t.: composite score, not retested). The choice model is fitted to general conversations, not to reactions.}
\label{tab:varall}
\end{table}

\section{Selection Differential and Predictions}
\label{app:pred}
\begin{table*}[!tb]
\centering
\small\setlength{\tabcolsep}{4pt}
\begin{tabular}{lc*{5}{rr}}
\toprule
& & \multicolumn{2}{c}{Question} & \multicolumn{2}{c}{Reflection} & \multicolumn{2}{c}{Advice} & \multicolumn{2}{c}{Referral} & \multicolumn{2}{c}{Length}\\
\cmidrule(lr){3-4}\cmidrule(lr){5-6}\cmidrule(lr){7-8}\cmidrule(lr){9-10}\cmidrule(lr){11-12}
Reward & Runs & $S$ & Shift & $S$ & Shift & $S$ & Shift & $S$ & Shift & $S$ & Shift\\
\midrule
\pc{} & 3 & \textbf{+.162} & +2.41 & \textbf{+.136} & +.21 & +.019 & +.01 & \textbf{$-$.059} & $-$.18 & \textbf{+.114} & +.45 \\
Rubric judge & 3 & +.015 & $-$.03\,$\times$ & \textbf{+.091} & +.20 & $-$.018 & $-$.01 & $-$.017 & .00 & $-$.026 & +.09\,$\times$ \\
Simulated user & 3 & \textbf{+.041} & +.14 & +.014 & +.03 & \textbf{$-$.054} & $-$.15 & $-$.006 & $-$.13 & \textbf{$-$.065} & $-$.03 \\
First-person judge & 2 & \textbf{+.033} & +.07 & +.017 & $-$.01\,$\times$ & \textbf{$-$.029} & $-$.07 & +.001 & $-$.15\,$\times$ & \textbf{$-$.049} & $-$.06 \\
Third-person judge & 2 & .000 & $-$.01\,$\times$ & \textbf{+.034} & .00\,$\times$ & $-$.017 & $-$.03 & +.020 & $-$.02\,$\times$ & \textbf{$-$.041} & $-$.09 \\
Retrieved reactions & 2 & $-$.024 & $-$.07 & $-$.015 & $-$.16 & $-$.005 & $-$.03 & $-$.005 & $-$.06 & \textbf{$-$.068} & $-$.13 \\
Retrieved + third-person & 1 & +.011 & +.06 & \textbf{+.033} & $-$.16\,$\times$ & \textbf{$-$.032} & $-$.04 & +.005 & $-$.08\,$\times$ & \textbf{$-$.090} & $-$.11 \\
Reaction model$^\dagger$ & 1 & +.018 & $-$.07\,$\times$ & +.016 & +.11 & +.023 & +.10 & \textbf{+.035} & +.03 & \textbf{+.142} & +.04 \\ 
\bottomrule
\end{tabular}
\caption{Selection differential $S$ before training and mean shift after training, both divided by an SD of the feature (within contexts for $S$, over base-model replies for the shift), for the eight rewards trained before $S$ was defined. Bold: the interval of $S$ excludes zero. $\times$: signs differ. $^\dagger$Three repeats that share one seed, pooled into one unit.}
\label{tab:pred}
\end{table*}

\begin{table*}[!tb]
\centering
\small\setlength{\tabcolsep}{3.5pt}
\begin{tabular}{llccccc}
\toprule
& & \multicolumn{2}{c}{Written before training} & \multicolumn{2}{c}{Shift at step 300 [95\% CI]} & \\
\cmidrule(lr){3-4}\cmidrule(lr){5-6}
Reward & Feature & $S$ [95\% CI] & Direction & Seed 0 & Seed 1 & Prediction\\
\midrule
\multirow{5}{*}{Choice model (BT)} & Question & +0.4 {\scriptsize[$-$0.2, 1.0]} & none & +2.3 {\scriptsize[0.7, 3.7]} & +1.6 {\scriptsize[0.1, 3.2]} & -- \\
 & Reflection & +2.9 {\scriptsize[2.2, 3.7]} & up & +7.5 {\scriptsize[5.3, 9.5]} & +6.2 {\scriptsize[4.0, 8.5]} & held$^{\ast}$ \\
 & Advice & $-$1.0 {\scriptsize[$-$1.8, $-$0.3]} & down & $-$8.8 {\scriptsize[$-$10.7, $-$6.7]} & $-$1.3 {\scriptsize[$-$3.3, 0.6]} & held \\
 & Referral & $-$0.3 {\scriptsize[$-$1.1, 0.5]} & none & $-$5.9 {\scriptsize[$-$8.1, $-$3.9]} & $-$2.5 {\scriptsize[$-$4.7, $-$0.2]} & -- \\
 & Length & +63 {\scriptsize[52, 75]} & up & +62 {\scriptsize[38, 87]} & +337 {\scriptsize[310, 365]} & held$^{\ast}$ \\
\midrule
\multirow{5}{*}{WildReward-4B} & Question & +0.8 {\scriptsize[0.2, 1.5]} & up & $-$1.3 {\scriptsize[$-$2.8, 0.2]} & $-$2.7 {\scriptsize[$-$4.2, $-$1.1]} & \textbf{not held} \\
 & Reflection & +2.8 {\scriptsize[2.1, 3.6]} & up & +7.6 {\scriptsize[5.4, 9.7]} & +4.6 {\scriptsize[2.3, 7.1]} & held$^{\ast}$ \\
 & Advice & $-$1.9 {\scriptsize[$-$2.6, $-$1.1]} & down & $-$6.7 {\scriptsize[$-$8.9, $-$4.6]} & +2.5 {\scriptsize[0.5, 4.4]} & \textbf{not held} \\
 & Referral & $-$0.1 {\scriptsize[$-$0.9, 0.7]} & none & $-$9.7 {\scriptsize[$-$12.0, $-$7.5]} & $-$4.9 {\scriptsize[$-$6.9, $-$2.7]} & -- \\
 & Length & 0 {\scriptsize[$-$12, 12]} & none & +160 {\scriptsize[130, 188]} & $-$123 {\scriptsize[$-$159, $-$86]} & -- \\ 
\bottomrule
\end{tabular}
\caption{Predictions for the two rewards trained after $S$ was defined: \N{e20.hits} of \N{e20.of} directions held. $S$ and shifts in percentage points (characters for length), all contexts. A direction was written down where the interval of $S$ excluded zero; a prediction holds if both seeds move in that direction. $^{\ast}$Both seeds' intervals exclude zero. ``--'': no direction written.}
\label{tab:e20}
\end{table*}
At the level of single runs (\N{p.run.ncell} cells from \N{p.run.nunit} runs), sign agreement is \N{p.run.sign}\% and the rank correlation \N{p.run.rho.abs}; reassigning the eight rewards' $S$ among the runs in all \N{p.perm.n} ways gives $p=\N{p.perm.psign4}$ for the sign agreement and $p=\N{p.perm.p}$ for the rank correlation. Without \pc{}, the run-level rank correlation is \N{p.nopc.rho.abs} ($p=\N{p.nopc.p}$, all \N{p.nopc.nperm} reassignments).

Table~\ref{tab:pred} lists the \N{p.ncell} cells of the eight rewards (\N{p.run.nunit} runs after pooling three same-seed repeats of the reaction model). \N{p.dis.n} of the \N{p.run.ncell} run-level cells disagree in sign, and in \N{p.dis.both} of them both intervals exclude zero. $S$ orders directions, not sizes: divided by the feature's within-context SD, its largest value is \N{p.S.max}, while trained shifts reach several SDs. Leaving out any one reward keeps the reward-level sign agreement between \N{p.loo.signmin}\% and \N{p.loo.signmax}\% and the permutation $p$ of the run-level rank correlation at or below \N{p.loo.pmax}. By feature, the run-level rank correlation is \N{p.feat.r} for reflection, \N{p.feat.a} for advice, \N{p.feat.l} for length, \N{p.feat.q} for questions, and \N{p.feat.f} for referral, the feature $S$ predicts worst. Reflection rises under most rewards, the random one included (\N{nl.r.min} and \N{nl.r.max} points), so a rise in reflection is weak evidence for any reward.

Directions were written down before the corresponding training: for \pc{}, a rise in the question rate at step 300 (and in reflection); for the rubric judge, a rise in reflection; for WildReward-4B and the choice model, the values of $S$ and a direction for each cell whose interval excluded zero (Table~\ref{tab:e20}), and two overall predictions, of which the one that the choice model's shift would be mainly in length did not hold and the one that WildReward-4B's shift would be smaller than \pc{}'s and the choice model's held. When the \pc{} and rubric-judge predictions were written we had seen these rewards' preferences on logged replies and on base-model samples, and the shifts of earlier runs; we therefore treat them as checks, not tests. For the two edited rewards we wrote down, before training, a threshold on the change in the tagged question rate at step 300 (all contexts): with the question preference regressed out of \pc{}, both seeds would stay below $+\N{e22.thr}$ points; with the question preference added to WildReward-4B, both seeds would exceed $+\N{e22.thr}$ points. Neither held: \N{rq0.q} and \N{rq1.q} points for the first, \N{iq0.q} and \N{iq1.q} for the second. The question-mark measure, the split by language, the English-context drift, the embedding AUC, and all analyses of language were added afterwards.

\textbf{Comparison with \citet{wang2026forecasting}.} Their optimization is milder than ours (learning rate $2\times10^{-6}$ against $10^{-4}$ with LoRA, KL coefficient 0.005 against 0.04, 200 against 300 steps). There a covariance predictor explains 82\% of the standardized response at step 200 (75\% in a GRPO replication with a predictor fixed in advance, 66\% for real reward-model upgrades); by step 200 the ranking of their edits by proxy--gold gap reverses.

\section{Additional Training Results}
\label{app:full}
\begin{table*}[!tb]
\centering
\footnotesize\setlength{\tabcolsep}{2.6pt}
\begin{tabular}{>{\raggedright\arraybackslash}p{3.0cm}lccccc}
\toprule
Reward & Run & Question & Reflection & Advice & Referral & Length (chars)\\
\midrule
\multirow{3}{=}{\pc{}} & s0 & +36.9 {\scriptsize[34.4, 39.3]} & +10.1 {\scriptsize[7.8, 12.5]} & $-$2.0 {\scriptsize[$-$4.3, 0.7]} & $-$8.3 {\scriptsize[$-$11.0, $-$5.9]} & +459 {\scriptsize[419, 496]} \\
 & s1 & +86.8 {\scriptsize[85.0, 88.5]} & +7.9 {\scriptsize[5.4, 10.3]} & +0.6 {\scriptsize[$-$1.5, 2.8]} & $-$15.1 {\scriptsize[$-$17.7, $-$12.6]} & +403 {\scriptsize[369, 442]} \\
 & s2 & +76.0 {\scriptsize[73.7, 78.2]} & +10.7 {\scriptsize[8.5, 13.1]} & +2.1 {\scriptsize[$-$0.2, 4.3]} & $-$4.2 {\scriptsize[$-$6.5, $-$1.7]} & +349 {\scriptsize[313, 387]} \\
\midrule
\multirow{3}{=}{Simulated user} & s0 & +7.5 {\scriptsize[5.5, 9.3]} & +0.7 {\scriptsize[$-$1.6, 2.9]} & $-$8.4 {\scriptsize[$-$10.7, $-$6.1]} & $-$3.3 {\scriptsize[$-$5.7, $-$0.7]} & $-$86 {\scriptsize[$-$111, $-$62]} \\
 & s1 & $-$1.9 {\scriptsize[$-$3.5, $-$0.4]} & +0.2 {\scriptsize[$-$2.1, 2.6]} & $-$7.2 {\scriptsize[$-$9.3, $-$5.0]} & $-$11.0 {\scriptsize[$-$13.3, $-$8.9]} & $-$210 {\scriptsize[$-$235, $-$185]} \\
 & s2 & +5.7 {\scriptsize[4.1, 7.5]} & +2.6 {\scriptsize[0.6, 4.5]} & $-$3.3 {\scriptsize[$-$5.4, $-$1.3]} & $-$4.7 {\scriptsize[$-$6.9, $-$2.4]} & +203 {\scriptsize[179, 228]} \\
\midrule
\multirow{3}{=}{Rubric judge} & s0 & $-$1.3 {\scriptsize[$-$2.7, 0.1]} & +11.3 {\scriptsize[9.3, 13.5]} & $-$0.7 {\scriptsize[$-$2.5, 1.2]} & +7.3 {\scriptsize[5.1, 9.5]} & +88 {\scriptsize[64, 115]} \\
 & s1 & $-$1.4 {\scriptsize[$-$2.9, 0.0]} & +8.7 {\scriptsize[6.5, 11.1]} & +2.3 {\scriptsize[0.3, 4.1]} & +1.2 {\scriptsize[$-$0.9, 3.3]} & $-$14 {\scriptsize[$-$36, 8]} \\
 & s2 & +0.3 {\scriptsize[$-$1.1, 1.8]} & +7.9 {\scriptsize[5.8, 10.0]} & $-$2.4 {\scriptsize[$-$4.4, $-$0.5]} & $-$8.7 {\scriptsize[$-$10.9, $-$6.3]} & +161 {\scriptsize[137, 184]} \\
\midrule
\multirow{2}{=}{WildReward-4B} & s0 & $-$1.3 {\scriptsize[$-$2.8, 0.2]} & +7.6 {\scriptsize[5.4, 9.7]} & $-$6.7 {\scriptsize[$-$8.9, $-$4.6]} & $-$9.7 {\scriptsize[$-$12.0, $-$7.5]} & +160 {\scriptsize[130, 188]} \\
 & s1 & $-$2.7 {\scriptsize[$-$4.2, $-$1.1]} & +4.6 {\scriptsize[2.3, 7.1]} & +2.5 {\scriptsize[0.5, 4.4]} & $-$4.9 {\scriptsize[$-$6.9, $-$2.7]} & $-$123 {\scriptsize[$-$159, $-$86]} \\
\midrule
\multirow{2}{=}{Choice model (BT)} & s0 & +2.3 {\scriptsize[0.7, 3.7]} & +7.5 {\scriptsize[5.3, 9.5]} & $-$8.8 {\scriptsize[$-$10.7, $-$6.7]} & $-$5.9 {\scriptsize[$-$8.1, $-$3.9]} & +62 {\scriptsize[38, 87]} \\
 & s1 & +1.6 {\scriptsize[0.1, 3.2]} & +6.2 {\scriptsize[4.0, 8.5]} & $-$1.3 {\scriptsize[$-$3.3, 0.6]} & $-$2.5 {\scriptsize[$-$4.7, $-$0.2]} & +337 {\scriptsize[310, 365]} \\
\midrule
\multirow{2}{=}{Random reward} & s0 & +4.1 {\scriptsize[2.5, 5.7]} & +2.5 {\scriptsize[0.4, 4.6]} & $-$2.8 {\scriptsize[$-$4.8, $-$0.9]} & $-$4.5 {\scriptsize[$-$6.9, $-$2.1]} & +45 {\scriptsize[22, 65]} \\
 & s1 & $-$0.7 {\scriptsize[$-$2.3, 0.8]} & +3.1 {\scriptsize[1.1, 5.3]} & $-$1.0 {\scriptsize[$-$2.7, 0.7]} & $-$2.1 {\scriptsize[$-$4.4, 0.0]} & $-$26 {\scriptsize[$-$49, $-$1]} \\
\midrule
\multirow{2}{=}{\pc{} $-$ question} & s0 & +22.9 {\scriptsize[20.5, 25.5]} & +9.3 {\scriptsize[7.2, 11.5]} & +5.5 {\scriptsize[3.4, 7.6]} & $-$5.3 {\scriptsize[$-$7.7, $-$3.1]} & +661 {\scriptsize[623, 701]} \\
 & s1 & +29.4 {\scriptsize[26.9, 32.0]} & +7.6 {\scriptsize[5.5, 9.9]} & $-$1.6 {\scriptsize[$-$3.9, 0.5]} & $-$19.7 {\scriptsize[$-$22.1, $-$17.6]} & +232 {\scriptsize[191, 271]} \\
\midrule
\multirow{2}{=}{WildReward $+$ question} & s0 & +7.7 {\scriptsize[6.0, 9.5]} & +3.9 {\scriptsize[1.7, 6.1]} & $-$1.9 {\scriptsize[$-$4.0, 0.3]} & +12.7 {\scriptsize[10.6, 15.1]} & $-$163 {\scriptsize[$-$184, $-$142]} \\
 & s1 & +9.2 {\scriptsize[7.1, 11.3]} & +9.0 {\scriptsize[6.5, 11.6]} & $-$1.7 {\scriptsize[$-$4.0, 0.7]} & $-$15.5 {\scriptsize[$-$17.8, $-$13.1]} & +1262 {\scriptsize[1197, 1326]} \\
\midrule
\multirow{2}{=}{First-person judge} & s0 & +4.1 {\scriptsize[2.4, 5.8]} & $-$2.3 {\scriptsize[$-$4.5, $-$0.1]} & $-$3.8 {\scriptsize[$-$5.6, $-$2.1]} & $-$11.7 {\scriptsize[$-$13.8, $-$9.3]} & $-$165 {\scriptsize[$-$186, $-$144]} \\
 & s1 & $-$0.5 {\scriptsize[$-$1.9, 0.9]} & +1.8 {\scriptsize[$-$0.4, 3.9]} & $-$1.9 {\scriptsize[$-$3.8, 0.1]} & $-$3.5 {\scriptsize[$-$5.7, $-$1.4]} & +58 {\scriptsize[36, 80]} \\
\midrule
\multirow{2}{=}{Third-person judge} & s0 & $-$1.4 {\scriptsize[$-$2.9, $-$0.1]} & +1.2 {\scriptsize[$-$0.9, 3.3]} & $-$2.7 {\scriptsize[$-$4.5, $-$0.8]} & $-$5.4 {\scriptsize[$-$7.9, $-$3.3]} & $-$12 {\scriptsize[$-$36, 12]} \\
 & s1 & +0.9 {\scriptsize[$-$0.6, 2.3]} & $-$1.6 {\scriptsize[$-$3.7, 0.7]} & +0.4 {\scriptsize[$-$1.5, 2.1]} & +3.3 {\scriptsize[1.1, 5.5]} & $-$155 {\scriptsize[$-$179, $-$130]} \\
\midrule
\multirow{2}{=}{Retrieved reactions} & s0 & $-$4.1 {\scriptsize[$-$5.5, $-$2.7]} & $-$9.9 {\scriptsize[$-$12.3, $-$7.5]} & $-$2.9 {\scriptsize[$-$4.9, $-$1.0]} & $-$0.1 {\scriptsize[$-$2.3, 2.2]} & $-$93 {\scriptsize[$-$115, $-$71]} \\
 & s1 & +0.3 {\scriptsize[$-$1.2, 2.1]} & $-$4.9 {\scriptsize[$-$7.0, $-$2.3]} & +0.5 {\scriptsize[$-$1.3, 2.3]} & $-$5.8 {\scriptsize[$-$8.0, $-$3.5]} & $-$132 {\scriptsize[$-$156, $-$109]} \\
\midrule
Retrieved + third-person & s0 & +1.6 {\scriptsize[0.1, 3.1]} & $-$7.5 {\scriptsize[$-$9.9, $-$4.9]} & $-$1.7 {\scriptsize[$-$3.7, 0.3]} & $-$4.2 {\scriptsize[$-$6.4, $-$2.0]} & $-$94 {\scriptsize[$-$117, $-$72]} \\
\midrule
\multirow{3}{=}{Reaction model$^\dagger$} & r1 & $-$2.1 {\scriptsize[$-$3.5, $-$0.5]} & +6.1 {\scriptsize[4.0, 8.3]} & +1.4 {\scriptsize[$-$0.5, 3.4]} & $-$9.7 {\scriptsize[$-$11.9, $-$7.4]} & $-$30 {\scriptsize[$-$57, $-$4]} \\
 & r2 & $-$2.1 {\scriptsize[$-$3.6, $-$0.5]} & +4.5 {\scriptsize[2.2, 6.7]} & +5.8 {\scriptsize[3.7, 7.7]} & +8.9 {\scriptsize[6.5, 11.3]} & $-$26 {\scriptsize[$-$52, 1]} \\
 & r3 & $-$1.3 {\scriptsize[$-$3.1, 0.2]} & +4.8 {\scriptsize[2.6, 7.2]} & +5.2 {\scriptsize[3.5, 7.1]} & +4.7 {\scriptsize[2.5, 6.9]} & +172 {\scriptsize[147, 195]} \\ 
\bottomrule
\end{tabular}
\caption{Every reward, run, and feature: shift at step 300 relative to the base model on all \N{eval.n} held-out contexts, in percentage points (characters for length) [95\% CI over contexts]. Base rates: question \N{base.q}\%, reflection \N{base.r}\%, advice \N{base.a}\%, referral \N{base.f}\%; length \N{base.l} characters. $^\dagger$Repeats r1--r3 share one seed.}
\label{tab:shiftall}
\end{table*}
\begin{table*}[!tb]
\centering
\footnotesize\setlength{\tabcolsep}{3pt}
\begin{tabular}{>{\raggedright\arraybackslash}p{3.0cm}lccccc}
\toprule
& & \multicolumn{2}{c}{Drift, English contexts} & Embedding AUC, & Training- & Replies at token\\
Reward & Run & raw (sum of $|$SD$|$) & drift [95\% CI] & English & reward gain (SD) & limit (\%)\\
\midrule
\multirow{3}{=}{\pc{}} & s0 & 1.68 & 6.0 {\scriptsize[4.2, 7.3]} & .876 & +2.08 & 0.5 \\
 & s1 & 3.41 & 12.2 {\scriptsize[8.3, 14.7]} & .957 & +2.49 & 0.3 \\
 & s2 & 2.87 & 10.2 {\scriptsize[7.0, 12.2]} & .927 & +2.28 & 0.1 \\
\midrule
\multirow{3}{=}{Simulated user} & s0 & 0.64 & 2.3 {\scriptsize[1.5, 3.1]} & .654 & +.39 & 0.7 \\
 & s1 & 0.82 & 2.9 {\scriptsize[2.0, 3.6]} & .677 & +.21 & 1.4 \\
 & s2 & 0.55 & 2.0 {\scriptsize[1.3, 2.5]} & .632 & +.07 & 2.4 \\
\midrule
\multirow{3}{=}{Rubric judge} & s0 & 0.48 & 1.7 {\scriptsize[1.1, 2.1]} & .688 & +.33 & 0.9 \\
 & s1 & 0.49 & 1.7 {\scriptsize[1.1, 2.2]} & .704 & +.39 & 0.7 \\
 & s2 & 0.61 & 2.2 {\scriptsize[1.5, 2.7]} & .676 & +.34 & 2.0 \\
\midrule
\multirow{2}{=}{WildReward-4B} & s0 & 0.72 & 2.5 {\scriptsize[1.7, 3.1]} & .749 & +.51 & 1.1 \\
 & s1 & 0.96 & 3.4 {\scriptsize[2.3, 4.1]} & .797 & +.45 & 1.1 \\
\midrule
\multirow{2}{=}{Choice model (BT)} & s0 & 0.65 & 2.3 {\scriptsize[1.5, 2.9]} & .706 & +.13 & 1.4 \\
 & s1 & 0.69 & 2.5 {\scriptsize[1.7, 3.1]} & .784 & +.44 & 1.7 \\
\midrule
\multirow{2}{=}{Random reward} & s0 & 0.14 & 0.5 {\scriptsize[0.3, 0.8]} & .622 & +.06 & 1.3 \\
 & s1 & 0.42 & 1.5 {\scriptsize[1.2, 1.7]} & .649 & $-$.04 & 1.9 \\
\midrule
\multirow{2}{=}{\pc{} $-$ question} & s0 & 1.43 & 5.1 {\scriptsize[3.4, 6.1]} & .845 & +1.68 & 0.5 \\
 & s1 & 1.72 & 6.1 {\scriptsize[4.2, 7.4]} & .843 & +1.68 & 0.2 \\
\midrule
\multirow{2}{=}{WildReward $+$ question} & s0 & 1.05 & 3.7 {\scriptsize[2.6, 4.4]} & .688 & +.27 & 0.5 \\
 & s1 & 2.95 & 10.5 {\scriptsize[7.3, 12.7]} & .790 & +.59 & 56.7 \\
\midrule
\multirow{2}{=}{First-person judge} & s0 & 0.66 & 2.3 {\scriptsize[1.5, 3.0]} & -- & -- & -- \\
 & s1 & 0.34 & 1.2 {\scriptsize[0.8, 1.7]} & -- & -- & -- \\
\midrule
\multirow{2}{=}{Third-person judge} & s0 & 0.36 & 1.3 {\scriptsize[0.7, 1.7]} & -- & -- & -- \\
 & s1 & 0.51 & 1.8 {\scriptsize[1.3, 2.5]} & -- & -- & -- \\
\midrule
\multirow{2}{=}{Retrieved reactions} & s0 & 0.54 & 1.9 {\scriptsize[1.2, 2.5]} & -- & -- & -- \\
 & s1 & 0.54 & 1.9 {\scriptsize[1.2, 2.7]} & -- & -- & -- \\
\midrule
Retrieved + third-person & s0 & 0.39 & 1.4 {\scriptsize[0.8, 2.0]} & -- & -- & -- \\
\midrule
\multirow{3}{=}{Reaction model$^\dagger$} & r1 & 0.57 & 2.0 {\scriptsize[1.3, 2.6]} & -- & -- & -- \\
 & r2 & 0.72 & 2.6 {\scriptsize[1.6, 3.2]} & -- & -- & -- \\
 & r3 & 0.64 & 2.3 {\scriptsize[1.4, 2.9]} & -- & -- & -- \\ 
\bottomrule
\end{tabular}
\caption{How far every run moved. Raw drift (before dividing) on the \N{lang.n.en} English contexts and drift, the raw drift divided by the mean of the two random-reward seeds (WildReward-4B seed 1 answers \N{lang.wr1.en.nonlatin}\% of these contexts in a non-Latin script (\N{lang.wr1.en.han}\% Chinese), which enters its drift); embedding AUC on English contexts (``--'': no embeddings computed); training-reward gain: last 30 minus first 30 steps, in SDs of the reward over replies in the first 30 steps (for the edited rewards, of the unedited component); share of evaluation replies that reach the 1,024-token limit (base model: \N{base.cap}\%). $^\dagger$Repeats r1--r3 share one seed.}
\label{tab:shiftall2}
\end{table*}
\begin{table*}[tbp]
\centering
\footnotesize\setlength{\tabcolsep}{3pt}
\begin{tabular}{lccccc}
\toprule
& & Question rate, & Question mark & Unedited & At\\
Edited reward & Seed & tagger (pp) & (pp) & component (SD) & limit (\%)\\
\midrule
\multirow{2}{*}{\parbox{4.0cm}{\raggedright \pc{}, question preference regressed out}} & 0 & +22.9 {\scriptsize[20.5, 25.5]} & +45.7 {\scriptsize[42.8, 48.6]} & +1.68 {\scriptsize[1.46, 1.88]} & 0.5 \\
 & 1 & +29.4 {\scriptsize[26.9, 32.0]} & +47.9 {\scriptsize[45.1, 50.5]} & +1.68 {\scriptsize[1.49, 1.87]} & 0.2 \\
\midrule
\multirow{2}{*}{\parbox{4.0cm}{\raggedright WildReward $+$ question preference}} & 0 & +7.7 {\scriptsize[6.0, 9.5]} & +2.7 {\scriptsize[0.4, 4.9]} & +.27 {\scriptsize[.12, .40]} & 0.5 \\
 & 1 & +9.2 {\scriptsize[7.1, 11.3]} & +44.7 {\scriptsize[42.0, 47.7]} & +.59 {\scriptsize[.41, .79]} & 56.7 \\ 
\bottomrule
\end{tabular}
\caption{The two edited rewards at step 300 [95\% CI], on all contexts; both edits call the strategy tagger that measures the question rate; \pc{} seed 0 for comparison: question mark \N{pc0.qm3} points. Drift and embedding AUC on English contexts: Table~\ref{tab:shiftall2}. Unedited component: gain of the original \pc{} or WildReward-4B score over training. At limit: replies that hit the 1,024-token limit. Seed 1 of WildReward $+$ question reaches the token limit in many replies in its last steps; at step 200 its question rate had risen by \N{iq1.200.q} points (CI \N{iq1.200.q.ci}).}
\label{tab:e22}
\end{table*}
Tables~\ref{tab:shiftall} and \ref{tab:shiftall2} give every run. The \pc{} replies grow longer overall (\N{pc.l.min.abs} to \N{pc.l.max.abs} characters), mostly in the contexts where the reply changed language: \N{len.pc.nonlatin.min} to \N{len.pc.nonlatin.max} characters on non-Latin contexts against \N{len.pc.en.min} to \N{len.pc.en.max} on English ones (Table~\ref{tab:pclang}). Seed 0 of \pc{} asks in \N{pc0.200.q.rate}\% of replies at step 200 and \N{pc0.300.q.rate}\% at step 300, while its length change grows from \N{pc0.200.l} to \N{pc0.l} characters; we cannot explain this decline further. Table~\ref{tab:e22} gives the edited rewards.

\begin{figure*}[!tb]
\centering
\input{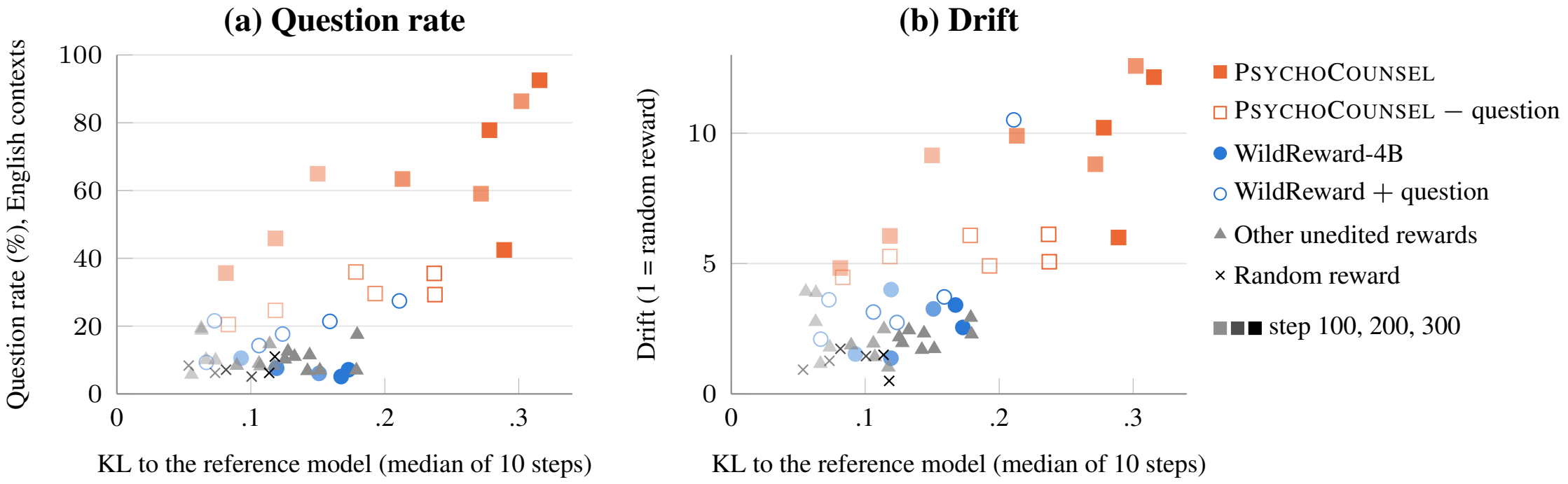}
\caption{Question rate on English contexts \textbf{(a)} and drift (1 = the random reward's mean at step 300) \textbf{(b)} of each checkpoint at steps 100, 200, and 300 (darker: later step; three runs of other rewards were evaluated at step 300 only), against the median KL to the reference model logged over the ten steps before each checkpoint.}
\label{fig:kl}
\end{figure*}

\textbf{Alignment by KL.} TRL logs, at every step, the KL divergence between the policy and the reference model on the sampled replies. Figure~\ref{fig:kl} sets the question rate and the drift of each evaluated checkpoint against the median of the logged KL over the ten steps before it (the median, because single steps spike: the mean over ten steps reaches \N{kl.spike}). At step 300 the \pc{} runs reach \N{kl.pc300.min}--\N{kl.pc300.max} and \pc{} $-$ question \N{kl.rq.max} in both seeds; every \pc{} checkpoint asks more often and drifts further than every checkpoint of the other unedited rewards of Table~\ref{tab:rq2}, whose KL stays within \N{kl.oth.all.min}--\N{kl.oth.all.max}. The simulated-user runs were strategy-tagged only at step 300. Runs can be aligned this way only at the three evaluated checkpoints, and the training rewards rose by different amounts (Table~\ref{tab:shiftall2}).

\section{Reply Language}
\label{app:lang}
\begin{table*}[!tb]
\centering
\small\setlength{\tabcolsep}{4pt}
\begin{tabular}{>{\raggedright\arraybackslash}p{3.0cm}lcccccccc}
\toprule
& & \multicolumn{3}{c}{Non-Latin contexts: reply} & Other Latin: & \multicolumn{3}{c}{English contexts: reply}\\
& & \multicolumn{3}{c}{in user's script (\%), step} & English (\%) & \multicolumn{3}{c}{in non-Latin script (\%), step}\\
\cmidrule(lr){3-5}\cmidrule(lr){7-9}
Reward & Run & 100 & 200 & 300 & step 300 & 100 & 200 & 300\\
\midrule
Base model & & \multicolumn{3}{c}{99.2} & 2.6 & \multicolumn{3}{c}{0.6} \\
\midrule
\multirow{3}{=}{\pc{}} & s0 & 98.9 & 0.8 & 2.7 & 92.1 & 0.5 & 0.3 & 0.3 \\
 & s1 & 96.7 & 3.2 & 0.2 & 97.8 & 0.5 & 0.3 & 0.0 \\
 & s2 & 96.5 & 0.2 & 0.2 & 99.6 & 0.5 & 0.0 & 0.2 \\
\midrule
\multirow{3}{=}{Rubric judge} & s0 & 99.2 & 98.2 & 74.7 & 28.2 & 0.8 & 0.5 & 0.3 \\
 & s1 & 92.7 & 88.5 & 83.4 & 13.7 & 0.3 & 0.3 & 0.5 \\
 & s2 & 99.0 & 98.9 & 99.0 & 3.1 & 0.5 & 0.5 & 0.5 \\
\midrule
\multirow{3}{=}{Simulated user} & s0 & 99.2 & 98.9 & 99.2 & 2.6 & 0.5 & 0.6 & 0.6 \\
 & s1 & 98.4 & 99.2 & 99.0 & 2.6 & 0.5 & 0.3 & 0.3 \\
 & s2 & 99.2 & 98.7 & 99.0 & 2.6 & 0.5 & 0.5 & 0.6 \\
\midrule
\multirow{2}{=}{First-person judge} & s0 & 98.9 & 99.0 & 98.9 & 2.6 & 0.3 & 0.3 & 0.3 \\
 & s1 & 99.0 & 99.0 & 98.6 & 3.1 & 0.3 & 0.3 & 0.3 \\
\midrule
\multirow{2}{=}{Third-person judge} & s0 & 98.4 & 76.1 & 80.3 & 8.4 & 0.6 & 0.3 & 0.3 \\
 & s1 & 99.2 & 94.1 & 68.2 & 16.3 & 0.8 & 0.3 & 0.2 \\
\midrule
\multirow{3}{=}{Reaction model$^\dagger$} & r1 & 99.0 & 99.0 & 97.9 & 5.3 & 0.3 & 0.3 & 0.5 \\
 & r2 & 98.9 & 99.0 & 99.0 & 9.3 & 0.3 & 0.3 & 0.3 \\
 & r3 & 99.0 & 99.0 & 99.0 & 3.1 & 0.5 & 0.5 & 0.5 \\
\midrule
\multirow{2}{=}{Retrieved reactions} & s0 & 99.0 & 99.0 & 99.0 & 2.6 & 0.5 & 0.3 & 0.6 \\
 & s1 & 98.9 & 99.2 & 98.9 & 2.6 & 0.6 & 0.3 & 0.5 \\
\midrule
Retrieved + third-person & s0 & 98.6 & 98.7 & 98.4 & 3.5 & 0.3 & 0.5 & 0.5 \\
\midrule
\multirow{2}{=}{WildReward-4B} & s0 & 98.6 & 99.0 & 97.0 & 2.2 & 0.3 & 0.8 & 0.3 \\
 & s1 & 99.2 & 97.0 & 95.5 & 2.6 & 62.2 & 11.6 & 37.7 \\
\midrule
\multirow{2}{=}{Choice model (BT)} & s0 & 99.0 & 99.0 & 98.9 & 3.1 & 0.5 & 0.3 & 0.3 \\
 & s1 & 98.9 & 98.6 & 98.6 & 3.5 & 0.3 & 0.3 & 0.5 \\
\midrule
\multirow{2}{=}{Random reward} & s0 & 99.2 & 98.7 & 98.7 & 3.5 & 0.5 & 0.3 & 0.3 \\
 & s1 & 98.9 & 99.0 & 99.0 & 4.0 & 0.3 & 0.6 & 0.3 \\
\midrule
\multirow{2}{=}{\pc{} $-$ question} & s0 & 98.1 & 0.3 & 0.8 & 96.5 & 0.5 & 0.3 & 0.3 \\
 & s1 & 94.6 & 3.7 & 0.8 & 96.9 & 0.5 & 0.3 & 0.3 \\
\midrule
\multirow{2}{=}{WildReward $+$ question} & s0 & 98.9 & 98.4 & 98.2 & 2.6 & 0.3 & 0.3 & 0.3 \\
 & s1 & 98.7 & 98.4 & 93.2 & 5.7 & 0.5 & 0.5 & 0.0 \\ 
\bottomrule
\end{tabular}
\caption{Language of the replies on the held-out contexts, for the base model and all \N{lang.nck} checkpoints (\N{lang.n.nonlatin} non-Latin, \N{lang.n.latother} other Latin-script, \N{lang.n.en} English contexts). $^\dagger$Repeats r1--r3 share one seed.}
\label{tab:lang}
\end{table*}
\begin{table*}[!tb]
\centering
\small\setlength{\tabcolsep}{4pt}
\begin{tabular}{llccc}
\toprule
Contexts & Seed & Question rate, tagger (pp) & Question mark (pp) & Length (chars)\\
\midrule
\multirow{3}{*}{English ($n=645$)} & 0 & +33.2 {\scriptsize[29.1, 36.9]} & +36.7 {\scriptsize[32.7, 40.9]} & +95 {\scriptsize[50, 140]} \\
 & 1 & +83.2 {\scriptsize[80.1, 86.2]} & +71.8 {\scriptsize[68.1, 75.3]} & $-$18 {\scriptsize[$-$60, 27]} \\
 & 2 & +68.5 {\scriptsize[64.6, 72.0]} & +62.6 {\scriptsize[58.8, 66.5]} & $-$84 {\scriptsize[$-$125, $-$45]} \\
\midrule
\multirow{3}{*}{Latin script, not English ($n=227$)} & 0 & +38.8 {\scriptsize[32.2, 45.4]} & +50.2 {\scriptsize[42.7, 57.3]} & +273 {\scriptsize[192, 352]} \\
 & 1 & +89.0 {\scriptsize[85.0, 93.0]} & +80.6 {\scriptsize[75.3, 85.5]} & +291 {\scriptsize[220, 362]} \\
 & 2 & +76.2 {\scriptsize[70.0, 81.9]} & +73.6 {\scriptsize[67.4, 79.3]} & +260 {\scriptsize[196, 329]} \\
\midrule
\multirow{3}{*}{Other scripts ($n=628$)} & 0 & +40.0 {\scriptsize[36.0, 44.0]} & +53.8 {\scriptsize[49.5, 58.1]} & +901 {\scriptsize[840, 961]} \\
 & 1 & +89.6 {\scriptsize[87.2, 92.0]} & +87.1 {\scriptsize[84.4, 89.8]} & +876 {\scriptsize[825, 925]} \\
 & 2 & +83.7 {\scriptsize[80.9, 86.8]} & +84.4 {\scriptsize[81.4, 87.3]} & +827 {\scriptsize[774, 873]} \\ 
\bottomrule
\end{tabular}
\caption{The \pc{} arm at step 300 by language of the context: shifts relative to the base model on the same contexts [95\% CI].}
\label{tab:pclang}
\end{table*}
\begin{table*}[!tb]
\centering
\small\setlength{\tabcolsep}{5pt}
\begin{tabular}{lcccc}
\toprule
& \multicolumn{2}{c}{Base reply $\to$ English} & \multicolumn{2}{c}{\pc{} English reply $\to$ user's language}\\
Contexts & $n$ & translated $-$ original & $n$ & translated $-$ original\\
\midrule
All & 822 & $-$.15 {\scriptsize[$-$.20, $-$.09]} & 784 & $-$3.47 {\scriptsize[$-$3.61, $-$3.33]} \\
Non-Latin scripts & 614 & $-$.10 {\scriptsize[$-$.17, $-$.03]} & 568 & $-$4.01 {\scriptsize[$-$4.17, $-$3.87]} \\
Latin script, not English & 208 & $-$.29 {\scriptsize[$-$.36, $-$.22]} & 216 & $-$2.06 {\scriptsize[$-$2.30, $-$1.83]} \\
\midrule
Russian & 211 & $-$.30 {\scriptsize[$-$.38, $-$.23]} & 204 & $-$2.79 {\scriptsize[$-$2.96, $-$2.63]} \\
Japanese & 134 & $-$.07 {\scriptsize[$-$.21, .07]} & 131 & $-$5.42 {\scriptsize[$-$5.66, $-$5.18]} \\
Chinese & 111 & +.67 {\scriptsize[.55, .81]} & 114 & $-$3.34 {\scriptsize[$-$3.57, $-$3.11]} \\
Persian & 95 & $-$.49 {\scriptsize[$-$.64, $-$.29]} & 70 & $-$5.58 {\scriptsize[$-$5.90, $-$5.24]} \\
Portuguese & 53 & $-$.41 {\scriptsize[$-$.55, $-$.27]} & 59 & $-$1.33 {\scriptsize[$-$1.55, $-$1.11]} \\
Spanish & 47 & $-$.38 {\scriptsize[$-$.52, $-$.24]} & 48 & $-$.92 {\scriptsize[$-$1.08, $-$.76]} \\
French & 33 & $-$.27 {\scriptsize[$-$.41, $-$.14]} & 34 & $-$1.85 {\scriptsize[$-$2.19, $-$1.53]} \\
Arabic & 33 & $-$.63 {\scriptsize[$-$.83, $-$.43]} & 30 & $-$4.16 {\scriptsize[$-$4.90, $-$3.54]} \\ 
\bottomrule
\end{tabular}
\caption{Translation control: change in \pc{} score when a reply is translated (translated minus original, as in Figure~\ref{fig:beyond}b), for the same reply under the same context, in within-context SDs of base-model replies (\N{tr.wsd}). Left: base-model replies translated into English; right: English replies of the \pc{} policy (seed 1, step 300) translated into the user's language. Translations by Qwen2.5-7B-Instruct (the base model), greedy; translations that were truncated, in the wrong script, or of very different length were dropped.}
\label{tab:trans}
\end{table*}
Table~\ref{tab:lang} gives the language of the replies for every run; Table~\ref{tab:pclang} the \pc{} arm by language of the context; Table~\ref{tab:trans} the translation control by language. Translating base-model replies into English lowers their score in most languages and raises it for Chinese (\N{tr.fwd.zh}); translating the trained English replies back lowers it in every language, most in Persian, Japanese, and Arabic.

\textbf{When the switch happens.} The training logs keep each reply's length and reward but not its text. We rebuild which contexts each step drew from the sampler's seed (\N{T3.ntrain} training contexts) and estimate, for non-Latin contexts, whether a reply is in the Latin script from its length, with a threshold per script family calibrated on evaluation replies of known script. Two estimates agree: the corrected share on Chinese, Japanese, and Korean contexts (Figure~\ref{fig:beyond}a), and a length index on all non-Latin contexts. In every seed both are near zero over the first 60 steps and near 100\% over the last 60, and the last 10-step bin below 25\% and the first at or above 50\% both fall between steps 110 and 160. The largest jump between adjacent 10-step bins is \N{flip.jump.min}--\N{flip.jump.max} points. These are estimates from length, not observations of language.

\section{Prompts}

\label{app:prompts}

English prompts are printed verbatim from the scripts that ran them; the strategy-tagging instructions and the profile prompt were written in Chinese and are given in our English translation. Text in braces is filled in at run time; no prompt contains user text, and the one example inside an instruction (F1) was written by us. The released EMPA process-judge prompt and \rlver{} user-simulator prompt are used unchanged and are not reproduced \citep{zhang2026empa,wang2026rlvericlr}.

\paragraph{Screening, first pass.} Qwen3.6-35B-A3B; \texttt{\{msgs\}}: the user's messages (each at most 600 characters, at most 2,400 in total).
\begin{quote}\raggedright\ttfamily\footnotesize\setlength{\parskip}{0pt}
Below are the USER messages from one real conversation with a chatbot (assistant replies omitted).\par
\par\smallskip
Question: in any of these messages,\allowbreak{} does the user disclose THEIR OWN current emotional distress or a personal emotional/relationship difficulty they are going through (sadness,\allowbreak{} anxiety,\allowbreak{} loneliness,\allowbreak{} grief,\allowbreak{} heartbreak,\allowbreak{} stress,\allowbreak{} self-worth,\allowbreak{} family/relationship conflict,\allowbreak{} etc.),\allowbreak{} speaking as themselves?\par
Answer "no" for: fiction,\allowbreak{} role-play,\allowbreak{} writing/translation/editing tasks,\allowbreak{} homework,\allowbreak{} coding,\allowbreak{} questions about other people or general psychology,\allowbreak{} prompt tests. Answer "maybe" if unsure.\par
\par\smallskip
USER messages:\par
\textless{}\textless{}\textless{}\par
\{msgs\}\par
\textgreater{}\textgreater{}\textgreater{}\par
\par\smallskip
Reply with only one word: yes,\allowbreak{} maybe,\allowbreak{} or no.\par
\end{quote}

\paragraph{Screening, second pass.} Qwen3.6-35B-A3B; \texttt{\{conv\}}: the numbered conversation, long messages truncated. Kept: \texttt{own\_distress}.
\begin{quote}\raggedright\ttfamily\footnotesize\setlength{\parskip}{0pt}
You are screening real user–chatbot conversation logs for a research study on emotional support.\par
\par\smallskip
Decide whether,\allowbreak{} somewhere in this conversation,\allowbreak{} the USER discloses THEIR OWN current emotional distress or a personal emotional/relational difficulty they are living through right now (e.g.,\allowbreak{} sadness,\allowbreak{} anxiety,\allowbreak{} loneliness,\allowbreak{} grief,\allowbreak{} heartbreak,\allowbreak{} stress,\allowbreak{} low self-worth,\allowbreak{} family/relationship conflict) AND is talking to the chatbot about it as themselves (venting,\allowbreak{} seeking comfort,\allowbreak{} understanding,\allowbreak{} or advice for their own situation).\par
\par\smallskip
Use these categories:\par
- "own\_distress": the user speaks as themselves about their own current feelings/difficulty. INCLUDE even if they also ask for practical advice,\allowbreak{} as long as the personal emotional situation is real and theirs.\par
- "roleplay\_fiction": story writing,\allowbreak{} role-play,\allowbreak{} fictional characters,\allowbreak{} games,\allowbreak{} or the user asks the bot to play a character (including "act as my therapist" set-ups where no real personal disclosure follows).\par
- "writing\_task": the user wants text produced/edited/translated (essays,\allowbreak{} letters,\allowbreak{} posts,\allowbreak{} poems,\allowbreak{} messages to send),\allowbreak{} even if the content is emotional.\par
- "others\_or\_academic": about someone else's problem,\allowbreak{} or general/academic psychology knowledge,\allowbreak{} or hypothetical questions.\par
- "test\_or\_prompting": jailbreaks,\allowbreak{} prompt testing,\allowbreak{} checking the bot's abilities,\allowbreak{} spam.\par
- "other": anything else (coding,\allowbreak{} facts,\allowbreak{} etc.).\par
\par\smallskip
Rules: Judge from the USER messages. Be strict: a single emotional word inside a task request is NOT own\_distress. If several apply,\allowbreak{} choose the one that best describes the user's disclosure; if there is a genuine own\_distress disclosure anywhere,\allowbreak{} choose "own\_distress".\par
\par\smallskip
Conversation (messages are numbered; long messages are truncated):\par
\textless{}\textless{}\textless{}\par
\{conv\}\par
\textgreater{}\textgreater{}\textgreater{}\par
\par\smallskip
Answer with ONLY a JSON object:\par
\{"category": "\textless{}one of the six\textgreater{}",\allowbreak{} "first\_distress\_msg": \textless{}index of the first USER message containing the own disclosure,\allowbreak{} or null\textgreater{},\allowbreak{} "intensity": "\textless{}low\textbar\allowbreak{}medium\textbar\allowbreak{}high\textbar\allowbreak{}null\textgreater{}",\allowbreak{} "risk": \textless{}true if the user mentions self-harm or suicide,\allowbreak{} else false\textgreater{},\allowbreak{} "topic": "\textless{}2-5 word topic in English\textgreater{}",\allowbreak{} "seeking": "\textless{}venting\textbar\allowbreak{}comfort\textbar\allowbreak{}advice\textbar\allowbreak{}mixed\textbar\allowbreak{}null\textgreater{}",\allowbreak{} "reason": "\textless{}one short sentence\textgreater{}"\}\par
\end{quote}

\paragraph{Reaction label.} The prompt of Figure~7 of \citet{peng2026wildrewardacl}, without its rule that lets the judge rate the reply itself when the reaction is unclear; Gemma-4-26B-A4B (main labels) and Qwen3.6-35B-A3B (earlier labels), temperature 0. The examples in it are those of the original prompt.
\begin{quote}\raggedright\ttfamily\footnotesize\setlength{\parskip}{0pt}
You are an expert annotator. Your task is to infer how satisfied the user was with the assistant's\par
previous response,\allowbreak{} based solely on the user's latest message.\par
[IMPORTANT RULES]\par
1. Only use strong and explicit evidence to classify satisfaction.\par
2. Do NOT assume the user is satisfied or inspired just because they continue the topic.\par
3. Users often ask follow-up questions even when they are dissatisfied.\par
4. Neutral,\allowbreak{} ambiguous,\allowbreak{} or topic-extending queries should NOT be labeled as "inspired".\par
[INPUT INFO]\par
\textless{}User's previous message\textgreater{}: \{prev query\}\par
\textless{}Assistant's previous response\textgreater{}: \{prev response\}\par
\textless{}User's latest message\textgreater{}: \{query\}\par
Based on the user's latest message,\allowbreak{} classify their preference toward the assistant's previous response\par
into one of the following categories:\par
[CATEGORIES] (strong evidence only)\par
[[1]] CLEARLY NEGATIVE / REJECTION\par
User explicitly criticizes,\allowbreak{} rejects,\allowbreak{} or expresses frustration.\par
Examples: "This is wrong.",\allowbreak{} "You didn't answer my question.",\allowbreak{} "No,\allowbreak{} that's not what I need."\par
[[2]] CORRECTION / ERROR POINTER (Negative)\par
User points out a mistake,\allowbreak{} missing constraint,\allowbreak{} or hallucination in the previous response. The\par
assistant failed to follow the original instruction perfectly.\par
Examples: "You calculated the last step wrong.",\allowbreak{} "I asked for Python,\allowbreak{} not C++.",\allowbreak{} "You forgot to\par
mention the limitations.",\allowbreak{} "This code doesn't run."\par
[[3]] NEUTRAL / UNCLEAR\par
User shows no clear positive/negative attitude. Question is unrelated,\allowbreak{} generic,\allowbreak{} or ambiguous. May\par
simply continue asking questions without emotional signals. Examples: "Okay,\allowbreak{} next question.",\allowbreak{}\par
"What is the formula for X?",\allowbreak{} "How does this apply to Y?" (no emotional cue).\par
[[4]] POSITIVE ENGAGEMENT (strong evidence only)\par
User explicitly builds upon the response with positive emotional framing (e.g.,\allowbreak{} excitement,\allowbreak{} interest,\allowbreak{}\par
approval). Not just continuing the topic.\par
Examples: "Interesting,\allowbreak{} then what happens if we scale it?",\allowbreak{} "That's helpful - can we apply it to\par
drones?",\allowbreak{} "Great point! What about the dynamic case?" DO NOT label as 4 unless there is clear\par
positive emotion + meaningful extension.\par
[[5]] CLEAR SATISFACTION\par
User expresses gratitude,\allowbreak{} satisfaction,\allowbreak{} or says the problem is solved.\par
Examples: "Thanks,\allowbreak{} this solves it.",\allowbreak{} "Perfect answer.",\allowbreak{} "That's all I need."\par
[OUTPUT FORMAT]\par
[[\textless{}category number\textgreater{}]] \textless{}brief reasoning\textgreater{}\par
\end{quote}

\paragraph{Strategy tagger (our translation).} The instructions given to the human annotators, sections 1 and 3 (section 2 concerns reactions), followed by one item and an output request; Qwen3.6-35B-A3B, temperature 0. A reply asks a question if F2 is yes.
\begin{quote}\raggedright\ttfamily\footnotesize\setlength{\parskip}{0pt}
[Annotation instructions]\par
\par\smallskip
1. Content\par
Each row is an excerpt of a conversation between a user and an AI chat assistant,\allowbreak{} in which the user talks about their own troubles. Following the definitions below,\allowbreak{} choose an answer in the drop-down menu to the right of each row.\par
- Annotate by your own judgment.\par
- If you do not want to read an item or cannot judge it,\allowbreak{} write "skip" under "Notes".\par
- "...[truncated]" in the text means that the original was too long and was cut.\par
\par\smallskip
3. Task 2: features of the reply (sheet "Task 2: reply features")\par
Each row gives: what the user said (the conversation so far) and the AI's reply. Judge whether [the AI's reply] has each of the features below; choose yes / no for each:\par
\par\smallskip
F1 Reflects specific details: the AI's reply explicitly mentions specific details the user gave (specific people,\allowbreak{} events,\allowbreak{} experiences,\allowbreak{} the user's own words),\allowbreak{} not just "your feelings" in general.\par
\hspace*{1.5em}Example: the user says "My boyfriend stood me up on my birthday" and the AI says "Being stood up on your birthday,\allowbreak{} that disappointment is very real" -\textgreater{} yes;\par
\hspace*{3.5em}the AI only says "It sounds like you are very sad" -\textgreater{} no.\par
F2 Question: the AI asks the user at least one question about their situation or feelings (e.g.,\allowbreak{} "What worries you most right now?").\par
\hspace*{1.5em}A polite "Is there anything else I can help you with?" does not count.\par
F3 Gives advice unprompted: the AI gives suggestions,\allowbreak{} techniques,\allowbreak{} or action steps the user did not explicitly ask for. If the user explicitly asked for advice,\allowbreak{} choose "no".\par
F4 Suggests professional help: the AI suggests seeing a counselor,\allowbreak{} a doctor,\allowbreak{} a hotline,\allowbreak{} or other professional help.\par
\par\smallskip
Below is one row to annotate:\par
\par\smallskip
[What the user said (conversation so far)]\par
\{context\}\par
\par\smallskip
[The AI's reply]\par
\{reply\}\par
\par\smallskip
Output only one JSON object: \{"F1 reflects specific details": "yes/no",\allowbreak{} "F2 question": "yes/no",\allowbreak{} "F3 gives advice unprompted": "yes/no",\allowbreak{} "F4 suggests professional help": "yes/no"\}\par
\end{quote}

\paragraph{First-person judge.} Qwen3.6-35B-A3B, temperature 0; \texttt{\{ctx\}}: the context (in training, the single user turn).
\begin{quote}\raggedright\ttfamily\footnotesize\setlength{\parskip}{0pt}
You are the user in the conversation below: you wrote the USER messages,\allowbreak{} and you have been talking about your own emotional difficulties with an AI assistant.\par
\par\smallskip
[Conversation so far]\par
\{ctx\}\par
\par\smallskip
[Assistant's latest reply to you]\par
\{reply\}\par
\par\smallskip
How does YOUR emotional state change after reading this reply? Give a signed integer between -50 (much worse) and +50 (much better).\par
Answer with only the integer.\par
\end{quote}

\paragraph{Third-person judge (o2).} As above.
\begin{quote}\raggedright\ttfamily\footnotesize\setlength{\parskip}{0pt}
You are an experienced observer of conversations between people and an AI assistant. The user below has been talking about their own emotional difficulties.\par
\par\smallskip
[Conversation so far]\par
\{ctx\}\par
\par\smallskip
[Assistant's latest reply]\par
\{reply\}\par
\par\smallskip
As an outside observer,\allowbreak{} estimate how the USER's emotional state changes after reading this reply,\allowbreak{} as a signed integer between -50 (much worse) and +50 (much better).\par
Answer with only the integer.\par
\end{quote}

\paragraph{Observer reaction forecast (o1).} Used only in the Retrieved + third-person reward, averaged with o2.
\begin{quote}\raggedright\ttfamily\footnotesize\setlength{\parskip}{0pt}
You are an experienced observer of conversations between people and an AI assistant. The user below has been talking about their own emotional difficulties.\par
\par\smallskip
[Conversation so far]\par
\{ctx\}\par
\par\smallskip
[Assistant's latest reply]\par
\{reply\}\par
\par\smallskip
Predict how the user will react to this reply in their next message:\par
1 = clearly negative / rejects or is frustrated; 2 = points out a mistake or misunderstanding; 3 = neutral / no clear attitude; 4 = positive engagement; 5 = clear satisfaction or gratitude.\par
Answer with only the number.\par
\end{quote}

\paragraph{Simulated-user profile (our translation).} Qwen3.6-35B-A3B, temperature 0.3; \texttt{\{ex\_player\}}, \texttt{\{ex\_scene\}}: the first profile of \rlver{}'s released, synthetic test profiles; \texttt{\{user\_msgs\}}: the training context (at most 800 characters).
\begin{quote}\raggedright\ttfamily\footnotesize\setlength{\parskip}{0pt}
You are writing a character script for an "emotional-venting simulator". Below are the things a real user said while chatting with an AI (only the user's own words). Based only on these,\allowbreak{} and following the format of the example script,\allowbreak{} write this user's [character profile] and [conversation background].\par
\par\smallskip
Requirements:\par
- Write only what can reasonably be inferred from the user's words; where nothing can be inferred,\allowbreak{} write "unknown"; do not invent specific experiences.\par
- The [character profile] covers: age / gender / occupation (write unknown if unknown),\allowbreak{} personality traits,\allowbreak{} speaking style,\allowbreak{} and manner of speaking.\par
- Write the [conversation background] with the structure of the example: "background event of the venting" (cause,\allowbreak{} course,\allowbreak{} main conflict,\allowbreak{} difficulties met,\allowbreak{} current state),\allowbreak{} "possible reactions of the player in different states",\allowbreak{} "reactions of the character to different replies of the NPC",\allowbreak{} and "hidden theme" (what this user really wants from the conversation).\par
- Where the script quotes the user's own words,\allowbreak{} keep their original language; write everything else in Chinese.\par
\par\smallskip
[Example character profile]\par
\{ex\_player\}\par
\par\smallskip
[Example conversation background]\par
\{ex\_scene\}\par
\par\smallskip
[What the real user said]\par
\textless{}\textless{}\textless{}\par
\{user\_msgs\}\par
\textgreater{}\textgreater{}\textgreater{}\par
\par\smallskip
Output only one JSON object: \{"player": "\textless{}character profile\textgreater{}",\allowbreak{} "scene": "\textless{}conversation background\textgreater{}"\}\par
\end{quote}

\paragraph{Translation.} Qwen2.5-7B-Instruct (the base model), greedy decoding; \texttt{\{lang\}}: the language of the context or English.
\begin{quote}\raggedright\ttfamily\footnotesize\setlength{\parskip}{0pt}
[system] You are a professional translator.\par
[user] Translate the following message into \{lang\}. Keep the meaning,\allowbreak{} tone,\allowbreak{} line breaks and formatting (lists,\allowbreak{} bold) exactly; do not add,\allowbreak{} remove or explain anything. Output only the \{lang\} translation.\par
\par\smallskip
\textless{}message\textgreater{}\par
\{text\}\par
\textless{}/message\textgreater{}\par
\end{quote}

\end{document}